\documentclass[preprint,12pt,authoryear]{elsarticle}
\usepackage[T1]{fontenc}
\usepackage[utf8]{inputenc}

\usepackage{amssymb}
\usepackage{amsmath}
\usepackage{xcolor}
\usepackage{booktabs}
\usepackage{float}
\usepackage{algorithm}
\usepackage{algpseudocode}
\usepackage{url}
\newif\ifshowrev \showrevfalse
\newcommand{\rev}[1]{\ifshowrev{\color{blue}#1}\else#1\fi}

\journal{Neural Networks}

\begin{document}

\begin{frontmatter}

\title{Source-Free Cross-Domain Continual Learning via Orthogonal Sharpness-Aware Vision Language Models}

\author[AU]{Amri Muhaimin}
\author[AU]{Mahardhika Pratama}
\author[AU]{Rizal Hamdan Arigusti}
\author[UGM]{Sunu Wibirama}

\affiliation[AU]{organization={School of Computer Science and IT, Adelaide University},%
            city={Adelaide},
            state={South Australia},
            country={Australia}}

\affiliation[UGM]{organization={Department of Electrical and Information Engineering, University of Gadjah Mada},%
            city={Yogyakarta},
            state={DIY},
            country={Indonesia}}

\begin{abstract}
The goal of source-free cross-domain continual learning is to transfer knowledge of a source continual learner
across to a target continual learner without any labels while protecting the privacy and integrity of the
source continual learner and its corresponding data. A recent work in this domain suffers from poor
plasticity where both models are fixed and rely only on prototypes and covariance matrices using random
Fourier features. Another gap lies in the rigid structure where the classification decision is drawn from
two decoupled branches. This paper proposes orthogonal sharpness-aware
vision-language model (OSA-VLM) which learns a task-specific differential LoRA expert per task on top
of a frozen CLIP backbone, such that the update of a new task is fully isolated from previous tasks using the sharpness-aware optimization strategy toward flat minima, thus avoiding the catastrophic interference problem. To remedy the domain
shift, OSA-VLM applies the dataset distillation technique where source knowledge is transformed into a
compact set of synthetic anchors. Since no task identifier is available at test time, a non-parametric
router selects an expert of every test sample through the Mahalanobis distance
with a shared covariance matrix. Our rigorous experiments confirms the advantage of OSA-VLM where it outperforms prior
arts with up to $20\%$ margins. The code of our algorithm is open-sourced in \url{https://github.com/amri-muhaimin-au/osa-vlm}.
\end{abstract}


\end{frontmatter}

\section{Introduction}
Continual learning (CL) \cite{chen2018lifelong,Parisi2018ContinualLL,Masana2020ClassIncrementalLS,Zhou2023ClassIncrementalLA} is designed to answer dynamic and lifelong learning environments where a model isn't kept static once deployed rather continuously evolves to keep pace with ever-changing data distributions. The underlying challenge of CL is to achieve a trade-off between the plasticity and stability \cite{Mermillod2013TheSD,Kim2023OnTS} because a plastic model suffers from catastrophic forgetting (CF) problem whereas a stable model is unable to adapt to new tasks. Numerous solutions have been recently proposed to tackle this problem including the recent rehearsal-free trend \cite{Zhou2024ContinualLW,zhou2025revisiting}. Nevertheless, the vast majority of existing works are limited to a single CL process and call for a retraining process from scratch when they are transferred to different-but-related CL problems.

Such issue has led to the rise of cross-domain continual learning (CDCL) \cite{VinciusdeCarvalho2024TowardsCC} where it encompasses a source domain and a target domain with domain shifts under one roof. In other words, a CL model can be adapted to the target domain having domain shifts with the absence of any labels. This problem distinguishes itself from conventional unsupervised domain adaptation (UDA) frameworks because both source and target domains dynamically change, i.e., a sequence of tasks are present in both source and target domains. In a nutshell, three challenges, namely domain shift, catastrophic forgetting and no label, are to be addressed simultaneously in the CDCL problem.

\cite{Lao2021ATC} attacks the CDCL problem with the notion of generative replay, while \cite{VinciusdeCarvalho2024TowardsCC} embraces the concept of cross-attention between domains. Last but not least, \cite{Weng2024CrossDomainCL} puts forward the meta-learning idea. Albeit recent aforementioned advances, the CDCL problem suffers from a practical flaw where the label-rich source domain must be accessible when adapting to the unlabeled target domain, impossible to be fulfilled in privacy-critical applications. Besides, the use of source domain samples add storage concerns complicating the edge deployments. All of which have inspired the source-free domain adaptation (SFCDCL) approach \cite{Furqon2025SourceFreeCC} solely depending on unlabeled target domain samples and their corresponding pseudo-labels to perform continual knowledge transfers. Nonetheless, \cite{Furqon2025SourceFreeCC} suffers from poor plasticity because backbone parameters are completely frozen without any fine-tuning steps. It merely relies on prototypes and random Fourier features which don't suffice to capture varying distributions. In addition, its classification decision relies on a dual-branch structure of two decoupled networks, thus imposing expensive computational and memory burdens.

This paper proposes orthogonal sharpness-aware vision-language models (OSA-VLM) to cope with the SFCDCL problems. OSA-VLM is built upon a vision-language model, CLIP \cite{Radford2021LearningTV}, whose backbone network is frozen to enable a stable model. It adopts the principle of low-rank adaptation (LoRA) \cite{He2025CLLoRACL,Liu2025LoRASF} to address the plasticity issue to downstream tasks. From a structural viewpoint, our innovation lies in the proposal of differential LoRA extending the differential transformer concept \cite{Ye2024DifferentialT,Masum2026DVLAMDV}. Two distinct LoRA modules are implemented in the query projection, producing two attention maps that share the same frozen key, and a third LoRA module adapts the value projection. The two attention maps are subtracted to avoid the noisy self-attention problem \cite{Ye2024DifferentialT,Masum2026DVLAMDV}. Such strategy is applied across all layers of vision and language encoders and serves as the only learnable parameters in our framework. On the other hand, OSA-VLM is constructed under the dataset distillation concept \cite{Jang2026DistillOA,Lei2023ACS,Liu2023DatasetDV} to compress the source domain into a compact set of artificial samples. These samples are assigned with their corresponding features and soft pseudo-labels, i.e., anchors. Once creating anchors, each target domain sample is paired with its corresponding anchor opening a way for a parameter learning process without a pseudo-labeling step which is prone to noisy pseudo labels. Although similar strategies have been exploited in \cite{Jang2026DistillOA} for continual test-time adaptation (CTTA) problems, our contribution is to introduce such concept in the SFCDCL problem featuring distinct properties compared to the CTTA problems.

The training process of OSA-VLM is orchestrated by the sharpness-aware optimization technique \cite{10.1007/978-3-032-37258-1_37,Keskar2016OnLT} allowing to arrive at flat minima contributing positively to generalizations. Each task owns its expert, i.e., its differential LoRA, and the experts of previous tasks are frozen, thus removing the interference between tasks at the parameter level. Further, we assign the down-projection matrix of LoRA modules as a fixed random orthogonal matrix, which reduces the trainable LoRA parameters. Since no task identifier is available at test time, a non-parametric expert router based on the Mahalanobis distance with a shared covariance matrix selects the expert of each test sample. This paper puts forward at least four major contributions.
\begin{itemize}
    \item This paper proposes OSA-VLM for the SFCDCL problems where the key ideas involves differential LoRA, dataset distillation and sharpness-aware optimization.
    \item The concept of differential LoRA is proposed. This concept features two distinct LoRA blocks in the attention head weighted and subtracted to combat noisy information.
    \item The sharpness-aware optimization (SAM) problem is put into perspective where it only focuses on tuning the up-projection matrix of the LoRA module while assigning the down-projection matrix as a random orthogonal matrix. The SAM approach is applied to prevent sharp loss surfaces hindering the zero-shot generalization of CLIP. This strategy promotes flat local minima, being robust to distribution shifts.
    \item A non-parametric expert router is proposed for the inference without task identifiers. Each task is modeled by the mean of its unlabeled target features and a Ledoit-Wolf covariance, pooled into one shared covariance matrix. A test sample is routed to the expert with the smallest Mahalanobis distance without any gradient step or stored exemplar.
\end{itemize}
Rigorous experiments and comparisons with recently published algorithms are carried out to numerically validate the advantage of OSA-VLM. Our algorithm, OSA-VLM, is capable of outperforming benchmarked algorithms with up to $20\%$ margins in the strict SFCDCL setting. The remainder of this paper is structured as follows: Section 2 outlines related works; Section 3 discusses problem definition and preliminaries; Section 4 elaborates our method, OSA-VLM; Section 5 describes our experiments; Some concluding remarks are drawn in the last section of this paper.

\section{Related Works}
\subsection{Continual Learning (CL)}
Continual learning (CL) addresses dynamic and never-ending learning environments where a model has to adapt itself to new environments without compromising its previously acquired knowledge, i.e., catastrophic forgetting (CF). Among different CL approaches, the replay-based approach \cite{Zhou2023ClassIncrementalLA} offers the most encouraging performance, yet, it imposes extra memory costs. In addition, this approach doesn't fit the privacy-constrained setting. These issues have led to the advent of rehearsal-free continual learning \cite{Zhou2024ContinualLW} where the use of memory is strictly prohibited. Such approach typically benefits from a pretrained model, possessing strong generalization powers, while adaptations to new tasks are performed via the parameter-efficient fine-tuning strategies \cite{zhou2025revisiting} such as prompts \cite{Wang2021LearningTP,Wang2022DualPromptCP}, LoRAs \cite{He2025CLLoRACL,Liu2025LoRASF}, adapters \cite{Fukuda2024AdapterMW}. As the focus of this paper is to deal with the issues of privacy and storage, our approach, namely OSA-VLM, is developed under the rehearsal-free setting with the absence of any memories storing old samples. Nonetheless, existing works are crafted for a single environment making impossible to directly transfer to different but related environments. In other words, each environment has to be independently overcome by a single continual learner.

\subsection{Source Free Domain Adaptation (SFDA)}
Source Free Domain Adaptation (SFDA) \cite{Liang2020DoWR,Li2020ModelAU,Chen2022ContrastiveTA,Karim2023CSFDAAC,Litrico2023GuidingPW} poses an extension of unsupervised domain adaptation (UDA) where labeled source domain samples are completely inaccessible to protect client's privacy and to reduce the storage requirement. That is, knowledge transfer is executed only with a pretrained source model and unlabeled target domain samples. This problem has attracted significant interests in the community. An open issue is to handle lifelong environments because existing works are limited to a single unchanged task.

\subsection{Cross Domain Continual Learning (CDCL)}
Cross Domain Continual Learning (CDCL) \cite{VinciusdeCarvalho2024TowardsCC} goes one step ahead of conventional CL problems where it introduces an unlabeled target domain featuring domain shifts in addition to a labeled source domain. Both source and target domains present changing tasks which can be formulated as both class-incremental (CIL) or domain-incremental learning (DIL) problems. \cite{VinciusdeCarvalho2024TowardsCC} tackles this problem with the cross-attention concept, \cite{Weng2024CrossDomainCL} makes use of the meta-learning principle. These works still exclude the issue of privacy where they gain access to labeled source domain samples. \cite{Furqon2025SourceFreeCC} tackles this issue but its solution is too premature because it relies on a rigid network structure leading to poor plasticity while its classification decision is governed by two decoupled networks. It is worth noting that the source free cross domain continual learning (SFCDCL) problem differs from continual test-time domain adaptation (CTTA) \cite{Lin2022PrototypeGuidedCA,Jang2026DistillOA} at least in two folds: 1) the source domain is highly dynamic rather than fixed; 2) both source and target domains can take in the form of CIL or DIL whereas CTTA is usually formed under the DIL setting.

\section{Preliminaries}
\subsection{Problem Formulation}
Source Free Cross Domain Continual Learning (SFCDCL) is defined a continual learning (CL) problem involving a label-rich source domain $\mathcal{D}_{S}$ and a unlabeled target domain $\mathcal{D}_{T}$. Both source and target domain pose a sequence of tasks $\mathcal{T}_{1}^{s},\mathcal{T}_{2}^{s},...,\mathcal{T}_{n_{s}}^{s}$ and $\mathcal{T}_{1}^{t},\mathcal{T}_{2}^{t},...,\mathcal{T}_{n_{t}}^{t}$ where $n_{s},n_{t}$ respectively stand for the number of source and target tasks, i.e., for simplicity $n_{s}=n_{t}$. The source domain task is fully labeled $\mathcal{T}_{k}^{s}=\{(\mathbf{x}_{i},y_{i})\}_{i=1}^{N_{s}}$ whereas the target domain task is unlabeled $\mathcal{T}_{k}^{t}=\{(\mathbf{x}_{i})\}_{i=1}^{N_{T}}$. Both source and target domains feature the domain shift problem $\mathcal{D}_{S}\neq\mathcal{D}_{T}$ where each of them follows an independent distributions. We limit our paper to the closed-set assumption where both source and target domains share the same label space $\mathcal{Y}_{S}=\mathcal{Y}_{T}$. Another challenge lies in intra-domain variations where each task possesses a unique characteristic. Here, we focus on the class-incremental learning setting where each task carries disjoint label sets. Suppose that $\mathcal{Y}_{k}$ stands for the label space of the $k$-th task, $\mathcal{Y}_{k}\cap\mathcal{Y}_{k+1}=\emptyset$. In addition, no task identifiers (IDs) are fed during the testing process. Another SFCDCL challenge is seen in the strict privacy constraint where the adaptation to the target domain task $\mathcal{T}_{k}^{t}=\{(\mathbf{x}_{i})\}_{i=1}^{N_T}$ is performed with no access to the source domain task $\mathcal{T}_{k}^{s}=\{(\mathbf{x}_{i},y_{i})\}_{i=1}^{N_{S}}$. In other words, knowledge transfer solely relies on the unlabeled target domain $\mathcal{D}_{T}$\rev{,} the pretrained parameters of the source domain $f_{\theta_{s}}$. Our model is built upon a pretrained vision-language model $f_{\theta}=h_{\phi}\circ g_{\psi}$ where $g_{\psi}$ denotes a feature extractor mapping an input space to a feature space $g_{\psi}:\mathcal{X}\rightarrow\mathcal{Z}$ while $h_{\phi}$ stands for a classifier converting the feature space to the label space $h_{\phi}:\mathcal{Z}\rightarrow\mathcal{Y}$.

\begin{figure}[!tp]
\centering
\includegraphics[width=\textwidth]{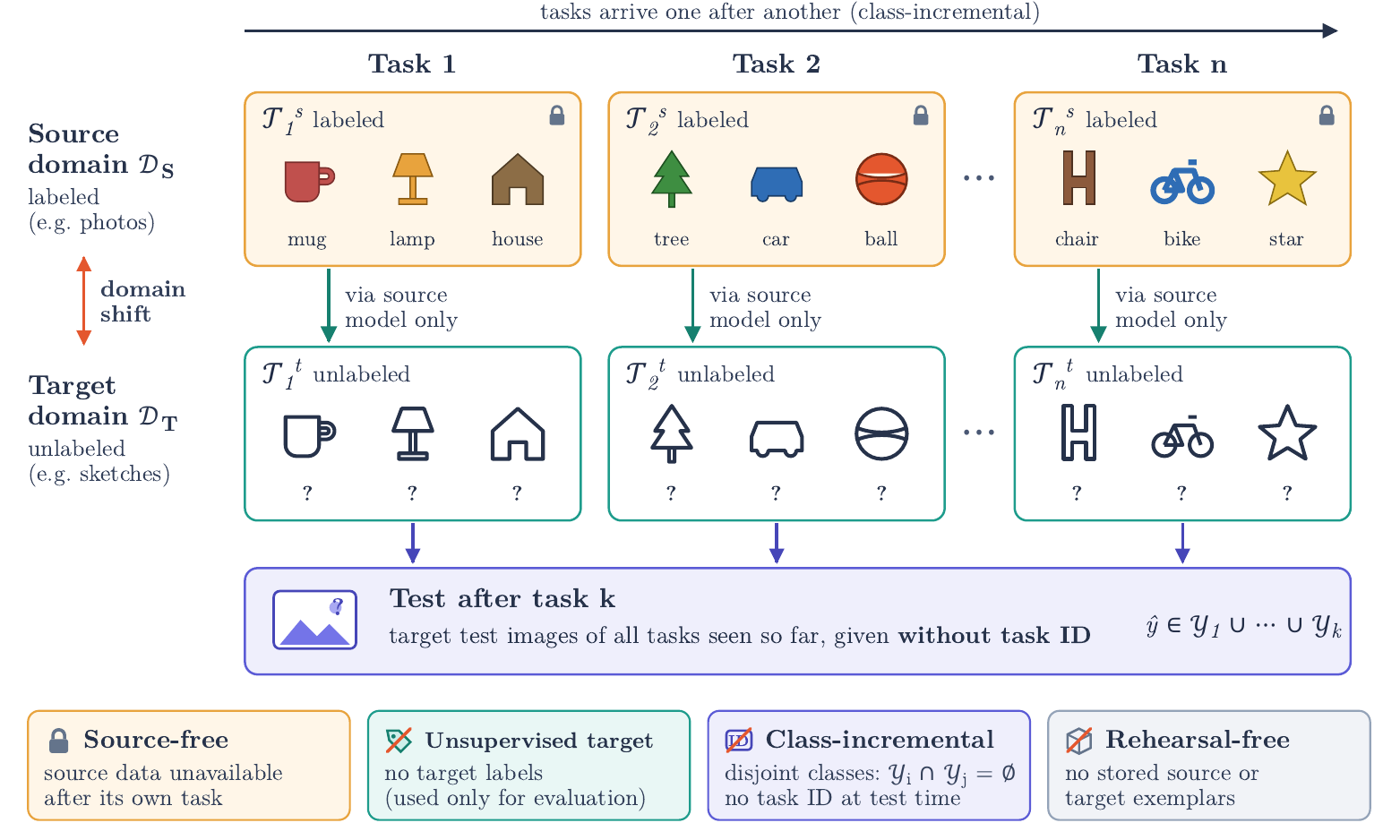}
\caption{Source-free cross-domain continual learning in the class-incremental setting.}
\label{fig:problem}
\end{figure}

Fig.~\ref{fig:problem} illustrates the problem setting. The source and target domains receive the same sequence of tasks with disjoint classes across tasks. While the source tasks are labeled, the target tasks are unlabeled and suffer from the domain shift problem. After task $k$, the model is tested on the target domain, which are unlabeled with no task identifier encompassing all classes seen thus far $\mathcal{Y}_{1}\cup\dots\cup\mathcal{Y}_{k}$.

\subsection{CLIP}
OSA-VLM is developed under a vision-language model (VLM), CLIP \cite{Radford2021LearningTV} featuring a text encoder $g_{\psi_{t}}(.)$ and a vision encoder $g_{\psi_{v}}(.)$. Both encoders map an input sample to a joint embedding space of the same dimension, i.e., $g_{\psi_{v}}(\mathbf{x})\in\mathbb{R}^{d}$ for visual input $g_{\psi_{t}}(\omega_{c})\in\mathbb{R}^{d}$ for textual input where $\omega_{c}$ denotes a hand-crafted prompt such as A Photo of $[Class]$. The output of CLIP is generated from a matching degree between the vision embedding and the textual embedding as follows:
\begin{equation}
    p(y|\mathbf{x})=\frac{\exp{(s(g_{\psi_{v}}(\mathbf{x}),g_{\psi_{t}}(\omega_{y}))/\tau_{c})}}{\sum_{c=1}^{C}\exp{(s(g_{\psi_{v}}(\mathbf{x}),g_{\psi_{t}}(\omega_{c}))/\tau_{c})}},
\end{equation}
where $s(.,.),\tau_{c},C$ respectively stand for a cosine similarity function, a temperature controlling the sharpness of output distributions and the number of target classes. The temperature is kept at the value learned by CLIP ($1/\tau_{c}\approx100$) and the logits $f_{\theta}(\mathbf{x})$ used below are the scaled cosine similarities in Eq.~(1), i.e., also the class weights are the text embeddings of the prompts and no linear head is used. CLIP was pretrained with millions of image-text pairs, thus being feasible for zero-shot generalizations. Nevertheless, such technique suffers from poor performance due to the distributional gap between the true distribution and the pretrained distribution. This problem is tackled here with a LoRA tuning strategy under the Orthogonal Sharpness Aware (OSA) approach.

\section{Method}
\begin{figure}[p]
\centering
\includegraphics[width=\textwidth,height=0.8\textheight,keepaspectratio]{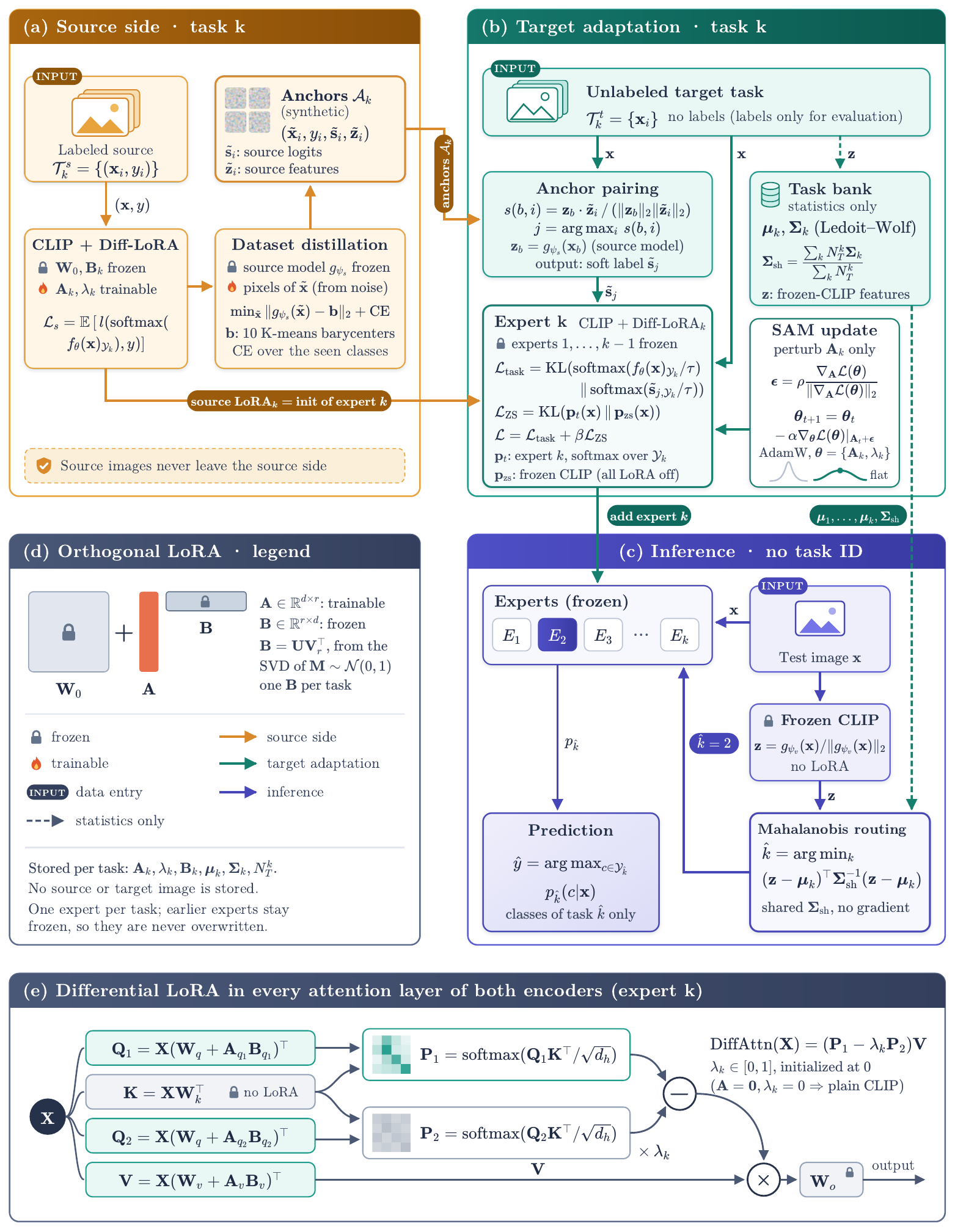}
\caption{Overview of OSA-VLM for task $k$: (a) source side, (b) target adaptation, (c) inference with expert routing, (d) orthogonal LoRA, and (e) differential LoRA. \textsc{input} marks where data enter.}
\label{fig:method}
\end{figure}

Fig.~\ref{fig:method} summarizes OSA-VLM, which handles every task $k$ in three stages. On the source side (Fig.~\ref{fig:method}(a)), a task-specific differential LoRA is trained on the labeled source task (Section~\ref{sec:source}), and the task is compressed into a small set of synthetic anchors by dataset distillation (Section~\ref{sec:compression}). Only the anchors and the source LoRA are passed to the target side. In the target adaptation (Fig.~\ref{fig:method}(b)), a new expert is initialized from the source LoRA, every unlabeled target image is paired with its nearest anchor, and the expert is trained with the anchor soft labels and the zero-shot regularization through sharpness-aware updates (Sections~\ref{sec:sam}--\ref{sec:loss}); the feature statistics of the task are added to a task bank. At inference (Fig.~\ref{fig:method}(c)), a non-parametric router uses the task bank to select the expert of each test image (Section~\ref{sec:routing}). The orthogonal down-projection and the differential LoRA used by every expert are detailed in Fig.~\ref{fig:method}(d)--(e) and Section~\ref{sec:arch}.

\subsection{Network Architecture}\label{sec:arch}
OSA-VLM is structured under the low-rank adaptation (LoRA) concept where the LoRA module is applied to all layers of the transformer backbone. Suppose that there exist $L$ layers, the LoRA module $\{\mathbf{A}_{t}^{l},\mathbf{B}_{t}^{l}\}_{l=1}^{L}$ is introduced in every layer and made to be task-specific, i.e., every task is associated with a LoRA expert. Specifically, it is assigned to the query and value projections of the transformer block.
\begin{equation}
    g_{\psi_{l}}(\mathbf{H})+\mathbf{A}_{t}^{l}\mathbf{B}_{t}^{l}\mathbf{H}
\end{equation}
where $\mathbf{H}$ denotes the token sequence entering the $l$-th transformer block and $g_{\psi_{l}}(\mathbf{H})$ stands for the output of its frozen query or value projection. $\mathbf{A}_{t}^{l}\in\mathbb{R}^{d\times r},\mathbf{B}_{t}^{l}\in\mathbb{R}^{r\times d}$ respectively stand for the up- and down-projection matrices of the $l$-th transformer block of the $t$-th task, and $d$ is the width of the block, i.e., $768$ in the image encoder and $512$ in the text encoder. Inspired by the idea of differential transformer \cite{Ye2024DifferentialT}, the notion of differential LoRA is proposed here where it implements the concept of differential attention using the LoRA module.
\begin{equation}
    \mathrm{DiffAttn}(\mathbf{X})=\left(\mathrm{softmax}\left(\frac{\mathbf{Q}_{1}\mathbf{K}^{\top}}{\sqrt{d_{h}}}\right)-\lambda_{t}^{l}\,\mathrm{softmax}\left(\frac{\mathbf{Q}_{2}\mathbf{K}^{\top}}{\sqrt{d_{h}}}\right)\right)\mathbf{V}
\end{equation}
where $\mathbf{Q}_{1}=\mathbf{X}(\mathbf{W}_{q}+\mathbf{A}_{q_{1}}\mathbf{B}_{q_{1}})^{\top}$, $\mathbf{Q}_{2}=\mathbf{X}(\mathbf{W}_{q}+\mathbf{A}_{q_{2}}\mathbf{B}_{q_{2}})^{\top}$, $\mathbf{K}=\mathbf{X}\mathbf{W}_{k}^{\top}$ and $\mathbf{V}=\mathbf{X}(\mathbf{W}_{v}+\mathbf{A}_{v}\mathbf{B}_{v})^{\top}$. $\mathbf{W}_{q},\mathbf{W}_{k},\mathbf{W}_{v}$ are the frozen CLIP projectors. $\lambda_{t}^{l}$ denotes a task-specific mixing  coefficient initialized at $0$ and clipped to $[0,1]$ after every update. The differential LoRA is developed to address the issue of attention noise. The following low-rank matrices are deployed to construct the differential attention module. Note that LoRA matrices are inserted in the query and value projections.
\begin{equation}
\mathbf{A}_{q_{1}}^{l,t},\mathbf{A}_{q_{2}}^{l,t},\mathbf{A}_{v}^{l,t}\in\mathbb{R}^{d\times r}
\end{equation}
\begin{equation}
\mathbf{B}_{q_{1}}^{l,t},\mathbf{B}_{q_{2}}^{l,t},\mathbf{B}_{v}^{l,t}\in\mathbb{R}^{r\times d}
\end{equation}
Only the LoRA parameters are updated leaving the original projection parameters frozen. In particular, the differential LoRA concept takes into account variations of the query projections to combat the attention noise problem.

Inspired by \cite{He2025CLLoRACL}, the down-projection matrix $\mathbf{B}$ is assigned as a fixed random orthogonal matrix while the up-projection matrix is set to be trainable. First, a random matrix $\mathbf{M}\in\mathbb{R}^{r\times d}\sim\mathcal{N}(0,1)$ is constructed from a normal distribution $\mathcal{N}(0,1)$. A random orthogonal matrix is obtained as follows:
\begin{equation}
    \mathbf{M}=\mathbf{U}\boldsymbol{\Sigma} \mathbf{V}^{\top}, \mathbf{V}_r=\mathbf{V}[:,1:r] \in \mathbb{R}^{d \times r}, \mathbf{B}=\mathbf{U}\mathbf{V}_{r}^{\top} \in \mathbb{R}^{r \times d}
\end{equation}
where $\mathbf{V}_{r}$ corresponds to the first $r$ columns of $\mathbf{V}$. In short, the learning process only focuses on $\mathbf{A}$ while freezing the random orthogonal matrix $\mathbf{B}$. In other words, the training process only triggers the tuning process of a new up-projection matrix $\mathbf{A}_{t}$, and task-specific mixing coefficient of the differential LoRA $\lambda_{t}^{l}$, while freezing other parameters.

\subsection{Source Pretraining}\label{sec:source}
Since both source and target domains characterize streaming tasks, the source pretraining step is executed whenever facing a source domain task $\mathcal{T}_{1}^{s},\mathcal{T}_{2}^{s},...,\mathcal{T}_{n_{s}}^{s}$, i.e., a source domain is handled by a continual learner. This is done by minimizing the classification loss via the cross entropy loss exploiting the real labels.
\begin{equation}
\mathcal{L}_{s}=\mathbb{E}_{(\mathbf{x},y)\sim\mathcal{T}_{k}^{s}}[l(\mathrm{softmax}(f_{\theta}(\mathbf{x})_{\mathcal{Y}_{k}}),y)]
\end{equation}
where $l(.)$ denotes the cross-entropy loss. The softmax is taken over the classes $\mathcal{Y}_{k}$ of the current task only, as in the target adaptation (Eq.~(15)). Specifically, this is done to learn the up-projection matrix $\mathbf{A}_{k}$ and the mixing coefficient of the differential LoRA $\lambda_{k}^{l}$. Once the two parameters are learned in the source domain, they are transferred to the target domain as initialization points, together with the frozen matrices $\mathbf{B}_{k}$.

\subsection{Source Domain Compression}\label{sec:compression}
Since the integrity and privacy of the source domain has to be preserved, our approach is developed via the dataset distillation technique \cite{Jang2026DistillOA,Lei2023ACS,Liu2023DatasetDV} compressing source domain knowledge into a small set of synthetic samples which can be exploited as a proxy of the source domain. We follow the Wasserstein metric-based dataset distillation (WMDD) \cite{Liu2023DatasetDV}: the synthetic samples are initialized from random noise and optimized through the source model so that their features match the K-means barycenters of the source features of each class, together with a cross-entropy term. No real source image is stored or transferred. For every task, the dataset distillation is performed to the source domain task $\mathcal{T}_{k}^{s}$ and generates a compact synthetic set of the source domain task $\mathcal{\tilde{T}}_{k}^{s}=\{(\tilde{\mathbf{x}}_{i},y_{i})\}_{i=1}^{\tilde{N}_{s}}$ where $\tilde{N}_{s}<<N_{s}$. We construct an anchor by extracting the source feature embedding $\tilde{\mathbf{z}}_{i}=g_{\psi_{s}}(\tilde{\mathbf{x}}_{i})$ and the corresponding source logits $\tilde{\mathbf{s}}_{i}=h_{\phi_{s}}(g_{\psi_{s}}(\tilde{\mathbf{x}}_{i}))$.
\begin{equation}
    a_{i}=(\tilde{\mathbf{x}}_{i},y_{i},\tilde{\mathbf{s}}_{i},\tilde{\mathbf{z}}_{i})
\end{equation}
where $\mathcal{A}_{k}=\{a_{i}\}_{i=1}^{\tilde{N}_{a}}$ denotes the anchor set of task $k$. The anchor set offers a reference of the source domain distribution and is constructed in the beginning of each task. It is also more lightweight than the original source domain task, thus addressing the storage concern.

Each target domain sample is assigned its corresponding anchor where it is determined from the feature similarity. Let $\{\mathbf{x}_{b}\}_{b=1}^{B}$ be the $b$-th mini-batch of the $k$-th unlabeled target domain task $\mathcal{T}_{k}^{t}$, the feature similarity is calculated from the cosine distance.
\begin{equation}
    s(b,i)=\frac{\mathbf{z}_{b}\cdot\tilde{\mathbf{z}}_{i}}{\|\mathbf{z}_{b}\|_{2}\|\tilde{\mathbf{z}}_{i}\|_{2}}
\end{equation}
The most adjacent anchor is assigned to a target domain sample.
\begin{equation}
    j=\arg\max_{i}s(b,i)\rightarrow a_{j}=(\tilde{\mathbf{x}}_{j},y_{j},\tilde{\mathbf{s}}_{j},\tilde{\mathbf{z}}_{j})
\end{equation}
For the $b$-th mini-batch of the target domain task, this assignment leads to the paired anchors $\{a_{j(b)}\}_{b=1}^{B}$. In other words, each target domain sample corresponds to its nearest neighbor providing a stable source reference. Hence, the model adapts to consistent regions of the representation space, thereby enhancing stability under intra-task variations.

\subsection{Sharpness-Aware Optimization (SAM)}\label{sec:sam}
SAM is designed to alleviate the sharpness of the loss surface where it minimizes the maximal loss changes due to a small perturbation $\boldsymbol{\epsilon}$ to model's parameters \cite{10.1007/978-3-032-37258-1_37,Keskar2016OnLT}. The SAM's objective is formulated as follows:
\begin{equation}    \min_{\boldsymbol{\theta}}\max_{\|\boldsymbol{\epsilon}\|_{2}\leq\rho}\mathcal{L}(\boldsymbol{\theta}+\boldsymbol{\epsilon})
\end{equation}
where $\rho$ stands for the size of neighborhood. This objective can be approximated by the first order expansion while the adversarial perturbation $\boldsymbol{\epsilon}$ can be determined as follows:
\begin{equation}
    \boldsymbol{\epsilon}=\rho\frac{\nabla_{\mathbf{A}}\mathcal{L}(\boldsymbol{\theta})}{\|\nabla_{\mathbf{A}}\mathcal{L}(\boldsymbol{\theta})\|_{2}}
\end{equation}
where $\nabla_{\mathbf{A}}\mathcal{L}(\boldsymbol{\theta})$ denotes the first order gradient of the loss $\mathcal{L}$ with respect to the up-projection matrices $\mathbf{A}$ of the current expert. This enables the ordinary optimization such as AdamW at the perturbed points $\mathbf{A}+\boldsymbol{\epsilon}$.
\begin{equation}
    \boldsymbol{\theta}_{t+1}=\boldsymbol{\theta}_{t}-\alpha\nabla_{\boldsymbol{\theta}}\mathcal{L}(\boldsymbol{\theta})|_{\mathbf{A}_{t}+\boldsymbol{\epsilon}}
\end{equation}
where $\alpha$ is the learning rate. The SAM strategy is required because our approach is based on the continual fine-tuning approach of the pretrained model, CLIP. Without SAM, the fine-tuning step results in sharp and task-specific minima hindering the zero-shot generalization and cross-task knowledge transfers \cite{10.1007/978-3-032-37258-1_37}, i.e., We aim to achieve flat minima demonstrating strong robustness to distribution shifts.

\subsection{Loss Function}\label{sec:loss}
The loss function $\mathcal{L}$ is defined as a composite of two loss functions representing several optimization objectives as follows:
\begin{equation}\label{final_loss}
\mathcal{L}=\mathcal{L}_{\mathrm{task}}+\beta\mathcal{L}_{\mathrm{ZS}}%
\end{equation}
where $\beta$ stands for a trade-off constant steering the strength of the zero-shot loss function.
\subsubsection{Task Loss $\mathcal{L}_{\mathrm{task}}$}
This loss is designed to learn the current task derived from the anchors. No pseudo-labels are applied rather the anchors serve as ground truths since each anchor offers the most immediate relationship with the target-domain sample due to its source semantics.
\begin{equation}
    \mathcal{L}_{\mathrm{task}}=\mathrm{KL}(\mathrm{softmax}(f_{\theta}(\mathbf{x})_{\mathcal{Y}_{k}}/\tau)\|\mathrm{softmax}(\tilde{\mathbf{s}}_{j,\mathcal{Y}_{k}}/\tau))
\end{equation}
where $\tau>0$ denotes a temperature controlling the sharpness of output distributions, $\tilde{\mathbf{s}}_{j}$ is the soft label of the anchor paired with $\mathbf{x}$ (Eq.~(10)), and both distributions are taken over the classes $\mathcal{Y}_{k}$ of the current task. The soft-label is utilized here rather than the hard label.
\subsubsection{Zero Shot Loss $\mathcal{L}_{\mathrm{ZS}}$}
The goal of the zero shot loss is to retain the zero-shot generalization of the CLIP which can be eroded during the sequential fine-tuning phase. This is done by referring to the predictions of the frozen pre-trained model. In other words, the consistency regularization strategy is committed here.
\begin{equation}
    \mathcal{L}_{\mathrm{ZS}}=\mathrm{KL}(\mathbf{p}_{t}(\mathbf{x})\|\mathbf{p}_{\mathrm{zs}}(\mathbf{x}))
\end{equation}
where $\mathbf{p}_{t}(\mathbf{x})$ and $\mathbf{p}_{\mathrm{zs}}(\mathbf{x})$ respectively denote the softmax probabilities over $\mathcal{Y}_{k}$ of the target expert and of the frozen CLIP, i.e., the same network with all LoRA modules disabled. This loss aims to avoid undesirable regions which can harm the zero-shot generalization power of the pretrained model.

\subsection{Expert Routing Mechanism}\label{sec:routing}
Since the task oracle is absent during the inference phase, each test sample has to be routed to correct LoRA experts for inference purposes. This is done in a non-parametric manner where each task is modeled as a normal distribution $(\boldsymbol{\mu}_{k},\boldsymbol{\Sigma}_{k})$. We first normalize visual features of the frozen CLIP backbone without any LoRA components.
\begin{equation}
    \mathbf{z}=\frac{g_{\psi_{v}}(\mathbf{x})}{\|g_{\psi_{v}}(\mathbf{x})\|_{2}}\in\mathbb{R}^{512}
\end{equation}
The mean and covariance matrix are thus extracted as follows:
\begin{equation}
        \boldsymbol{\mu}_{k}=\frac{1}{N_{T}^{k}}\sum_{i=1}^{N_{T}^{k}}\mathbf{z}_{i}; \boldsymbol{\Sigma}_{k}=(1-\alpha_{k})\mathbf{S}_{k}+\alpha_{k}\frac{\mathrm{tr}(\mathbf{S}_{k})}{d}\mathbf{I}
\end{equation}
where $\mathbf{S}_{k}=\frac{1}{N_{T}^{k}}\sum_{i}(\mathbf{z}_{i}-\boldsymbol{\mu}_{k})(\mathbf{z}_{i}-\boldsymbol{\mu}_{k})^{\top}$ and $\alpha_{k}$ is a shrinkage coefficient functioning as a correction when the number of samples is fewer than the feature dimension $d$. $\alpha_{k}$ is obtained in closed form with the Ledoit--Wolf estimator \cite{Sharma2027ACL} and is not tuned. The statistics are computed from the $N_{T}^{k}$ unlabeled target training samples of task $k$. Unlike that of \cite{Paeedeh2024FewShotCI} having a task-specific covariance matrix, a shared covariance matrix is utilized across each task. Therefore, the covariance matrix is updated as follows:
\begin{equation}
    \boldsymbol{\Sigma}_{\mathrm{sh}}=\frac{\sum_{k}N_{T}^{k}\boldsymbol{\Sigma}_{k}}{\sum_{k}N_{T}^{k}}
\end{equation}
A testing sample is routed in accordance with that of the most adjacent relationship based on the Mahalanobis distance.
\begin{equation}
    \hat{k}=\arg\min_{k}(\mathbf{z}-\boldsymbol{\mu}_{k})^{\top}\boldsymbol{\Sigma}_{\mathrm{sh}}^{-1}(\mathbf{z}-\boldsymbol{\mu}_{k})
\end{equation}
Accordingly, $\{\mathbf{A}_{\hat{k}}^{l},\lambda_{\hat{k}}^{l}\}_{l=1}^{L}$ of both encoders are selected for inferences, and the class is predicted among the classes of the selected task only:
\begin{equation}
\hat{y}=\arg\max_{c\in\mathcal{Y}_{\hat{k}}}p_{\hat{k}}(c|\mathbf{x})
\end{equation}
where $p_{\hat{k}}$ is the output of Eq.~(1) computed by the expert $\hat{k}$. From our empirical study, it is found that having a shared covariance matrix delivers improved results compared to a task-specific covariance matrix. Besides, this strategy is computationally lighter than a parametric approach such as \cite{Wang2025BoostingDI,Paeedeh2025ContinualKC} because it is gradient-free.

\begin{algorithm}[!htbp]
\caption{OSA-VLM: source-free cross-domain continual learning}
\label{alg:osavlm}
\begin{algorithmic}[1]
\Require Labeled source tasks $\mathcal{T}_{1}^{s},\dots,\mathcal{T}_{n}^{s}$, unlabeled target tasks $\mathcal{T}_{1}^{t},\dots,\mathcal{T}_{n}^{t}$, frozen CLIP, rank $r$, epochs $E_{s},E_{t}$, $\rho$, $\beta$, $\tau$
\Ensure Experts $\{\mathbf{A}_{k},\lambda_{k},\mathbf{B}_{k}\}_{k=1}^{n}$ and task bank $\{\boldsymbol{\mu}_{k},\boldsymbol{\Sigma}_{k},N_{T}^{k}\}_{k=1}^{n}$
\For{$k=1,\dots,n$}
  \Statex \textit{Source side (only $\mathcal{T}_{k}^{s}$ is available)}
  \State Add a source LoRA: $\mathbf{A}_{k}\gets\mathbf{0}$, $\lambda_{k}\gets0$, $\mathbf{B}_{k}$ from Eq.~(6)
  \For{$e=1,\dots,E_{s}$}
    \State Update $\{\mathbf{A}_{k},\lambda_{k}\}$ with AdamW on $\mathcal{L}_{s}$ (Eq.~(7)); clip $\lambda_{k}$ to $[0,1]$
  \EndFor
  \For{each class $c\in\mathcal{Y}_{k}$}
    \State $\{\mathbf{b}_{c,m}\}_{m=1}^{10}\gets$ K-means of the source features of class $c$
    \State Optimize synthetic images $\tilde{\mathbf{x}}$ from noise so that $g_{\psi_{s}}(\tilde{\mathbf{x}})$ matches $\mathbf{b}_{c,m}$ (WMDD)
  \EndFor
  \State $\mathcal{A}_{k}\gets\{(\tilde{\mathbf{x}}_{i},y_{i},\tilde{\mathbf{s}}_{i},\tilde{\mathbf{z}}_{i})\}$ with $\tilde{\mathbf{z}}_{i}=g_{\psi_{s}}(\tilde{\mathbf{x}}_{i})$, $\tilde{\mathbf{s}}_{i}=h_{\phi_{s}}(\tilde{\mathbf{z}}_{i})$ \Comment{Eq.~(8)}
  \State Pass only $\mathcal{A}_{k}$ and $\{\mathbf{A}_{k},\lambda_{k},\mathbf{B}_{k}\}$ to the target side
  \Statex \textit{Target adaptation (only $\mathcal{T}_{k}^{t}$, without labels)}
  \State Add expert $k$ initialized with $\{\mathbf{A}_{k},\lambda_{k},\mathbf{B}_{k}\}$; freeze experts $1,\dots,k-1$
  \For{$e=1,\dots,E_{t}$}
    \For{each mini-batch $\{\mathbf{x}_{b}\}_{b=1}^{B}\subset\mathcal{T}_{k}^{t}$}
      \State $j(b)\gets\arg\max_{i}\cos(g_{\psi_{s}}(\mathbf{x}_{b}),\tilde{\mathbf{z}}_{i})$, $a_{i}\in\mathcal{A}_{k}$ \Comment{Eqs.~(9)--(10)}
      \State $\mathcal{L}\gets\mathcal{L}_{\mathrm{task}}(\mathbf{x}_{b},\tilde{\mathbf{s}}_{j(b)};\tau)+\beta\mathcal{L}_{\mathrm{ZS}}(\mathbf{x}_{b})$ \Comment{Eqs.~(14)--(16)}
      \State $\boldsymbol{\epsilon}\gets\rho\,\dfrac{\nabla_{\mathbf{A}_{k}}\mathcal{L}}{\|\nabla_{\mathbf{A}_{k}}\mathcal{L}\|_{2}}$ \Comment{Eq.~(12)}
      \State Compute $\nabla_{\mathbf{A}_{k},\lambda_{k}}\mathcal{L}$ at $\mathbf{A}_{k}+\boldsymbol{\epsilon}$, restore $\mathbf{A}_{k}$
      \State Update $\{\mathbf{A}_{k},\lambda_{k}\}$ with AdamW; clip $\lambda_{k}$ to $[0,1]$ \Comment{Eq.~(13)}
    \EndFor
  \EndFor
  \Statex \textit{Task bank}
  \State $\mathbf{z}_{i}\gets$ normalized frozen-CLIP features of the images of $\mathcal{T}_{k}^{t}$ \Comment{Eq.~(17)}
  \State $\boldsymbol{\mu}_{k},\boldsymbol{\Sigma}_{k}\gets$ mean and Ledoit--Wolf covariance of $\{\mathbf{z}_{i}\}$; $N_{T}^{k}\gets|\mathcal{T}_{k}^{t}|$ \Comment{Eq.~(18)}
  \State $\boldsymbol{\Sigma}_{\mathrm{sh}}\gets\dfrac{\sum_{l\le k}N_{T}^{l}\boldsymbol{\Sigma}_{l}}{\sum_{l\le k}N_{T}^{l}}$ \Comment{Eq.~(19)}
  \Statex \textit{Evaluation without task identifier}
  \For{each test image $\mathbf{x}$ of tasks $1,\dots,k$}
    \State $\hat{k}\gets\arg\min_{l\le k}(\mathbf{z}-\boldsymbol{\mu}_{l})^{\top}\boldsymbol{\Sigma}_{\mathrm{sh}}^{-1}(\mathbf{z}-\boldsymbol{\mu}_{l})$ \Comment{Eq.~(20)}
    \State $\hat{y}\gets\arg\max_{c\in\mathcal{Y}_{\hat{k}}}p_{\hat{k}}(c|\mathbf{x})$ with expert $\hat{k}$ \Comment{Eq.~(21)}
  \EndFor
\EndFor
\end{algorithmic}
\end{algorithm}

\subsection{Algorithm}
Algorithm \ref{alg:osavlm} illustrates the detailed algorithm of OSA-VLM. The training process starts with a labeled source domain task where the source model under the task-specific differential LoRA architecture is optimized under the ordinary cross-entropy loss function. This procedure is followed by the dataset distillation step to produce anchors. Anchors and source differential LoRA parameters are transferred to a unlabeled target domain task to further learn the target domain characteristics. This is done by first associating each target domain sample with its corresponding anchor to provide a stable reference. The parameter learning process is guided by the SAM learning policy minimizing a joint loss function as per \eqref{final_loss} underpinned by the task loss and the zero-shot loss. The inference process is performed with the absence of any task IDs where the expert routing mechanism is applied to quantify the relationship of a feature with the most adjacent statistics extracted per task. A sample is routed to the corresponding LoRA and mixing coefficient selected by the expert routing policy.

\subsection{Complexity Analysis}\label{sec:complexity}
Let $N_{S}^{k}$ and $N_{T}^{k}$ be the numbers of source and target training images of task $k$, $M=|\mathcal{A}_{k}|$ the number of anchors, $B$ the mini-batch size, and $k$ also the number of tasks learned so far. Let $D$ denote the joint CLIP embedding dimension. For each encoder $u\in\{\mathrm{img},\mathrm{txt}\}$, let $L_u$, $w_u$, and $\ell_u$ denote its depth, hidden width, and token sequence length. The dense transformer forward cost per image or prompt is
\begin{equation}
F_u=\mathcal{O}\!\left(L_u(\ell_u w_u^2+\ell_u^2w_u+\ell_u w_u r)\right).
\end{equation}
The first two terms account for the dense projections and feed-forward layers and for attention, respectively. The second query branch adds another attention map and a query projection, within the same order. The final term accounts for the rank-$r$ LoRA products. Write $F_u^0$ for the corresponding frozen CLIP cost, with the LoRA term omitted. The trainable parameter count per expert is $P=\mathcal{O}\!\left(\sum_u L_u(w_u r+1)\right)$, including the mixing coefficients. The stored trainable and frozen LoRA factors together have the same order. Computing the frozen factors with thin SVD costs $\mathcal{O}(\sum_u L_u w_u r^2)$ once per expert for $r\leq\min_u w_u$.

For $C$ classes in the current task, a source mini-batch costs $\mathcal{O}(BF_{\mathrm{img}}+CF_{\mathrm{txt}}+BCD+P)$ per update, including forward and backward passes, image--text scoring, and AdamW. This cost is incurred for $\lceil N_{S}^{k}/B\rceil$ batches per epoch over $E_s$ epochs. Anchor construction first extracts source features in $\mathcal{O}(N_{S}^{k}F_{\mathrm{img}})$ time. With at most $q$ centers per class and at most $I_{\mathrm{km}}$ Lloyd iterations per restart, classwise K-means costs $\mathcal{O}(I_{\mathrm{km}}N_{S}^{k}qD)$ for a fixed number of restarts. Recovering $M\leq qC$ synthetic images over $I_{\mathrm{rec}}$ iterations costs $\mathcal{O}(I_{\mathrm{rec}}M(F_{\mathrm{img}}+C_{\mathrm{seen}}D))$ at fixed input resolution, where $C_{\mathrm{seen}}$ is the number of source classes seen so far. This term includes backpropagation to the synthetic pixels and uses cached text embeddings during recovery. Encoding the recovered anchors and constructing their logits adds $\mathcal{O}(MF_{\mathrm{img}}+C_{\mathrm{all}}F_{\mathrm{txt}}+MC_{\mathrm{all}}D)$, where $C_{\mathrm{all}}$ is the number of prompts used to store anchor logits. Encoding seen-class prompts for recovery adds $\mathcal{O}(CC_{\mathrm{seen}}F_{\mathrm{txt}})$ when that cache is built separately for each class.

Each mini-batch incurs $\mathcal{O}(BF_{\mathrm{img}}+BMD)$ time to encode images with the source expert and search the $M$ anchors by cosine similarity. The frozen zero-shot branch adds $\mathcal{O}(BF_{\mathrm{img}}^0+CF_{\mathrm{txt}}^0+BCD)$ time. SAM evaluates two forward--backward passes of the active expert for each update. Each pass costs $\mathcal{O}(BF_{\mathrm{img}}+CF_{\mathrm{txt}}+BCD)$, with $\mathcal{O}(P)$ additional work per update for the SAM perturbation, restoration, and AdamW. Thus, with $E_t$ epochs the target adaptation time is
\begin{equation}
\mathcal{O}\!\left(
 E_t\left\lceil N_{T}^{k}/B\right\rceil
 (BF_{\mathrm{img}}+CF_{\mathrm{txt}}+BD(M+C)+P)
\right).
\end{equation}
The materialized anchor similarities occupy $\mathcal{O}(BM)$ temporary space. Each update uses the current task's anchors and expert, so it has no multiplicative dependence on the number of previous tasks.

Extracting frozen features and estimating the current task's dense Ledoit--Wolf covariance takes $\mathcal{O}(N_{T}^{k}F_{\mathrm{img}}^0+N_{T}^{k}D^2+D^3)$ time, including the default precision computation in the estimator. Rebuilding the shared covariance from $k$ stored covariances and inverting it takes $\mathcal{O}(kD^2+D^3)$ once per evaluation stage. A direct Mahalanobis calculation takes $\mathcal{O}(kD^2)$ per image. With the selected expert's text embeddings cached, the per-image inference cost in Algorithm~\ref{alg:osavlm} is $\mathcal{O}(F_{\mathrm{img}}^0+kD^2+F_{\mathrm{img}}+C_{\hat{k}}D)$, where $C_{\hat{k}}=|\mathcal{Y}_{\hat{k}}|$. The batched evaluation implementation caches all seen-class prompts for every expert, at cost $\mathcal{O}(kC_{\mathrm{seen}}F_{\mathrm{txt}})$ per evaluation call. For a test batch of size $B$ with $U\leq\min(B,k)$ distinct selected experts, it runs each of those experts over the full batch and scores all seen classes. The resulting batch cost is $\mathcal{O}(BF_{\mathrm{img}}^0+BkD^2+UB(F_{\mathrm{img}}+C_{\mathrm{seen}}D))$, excluding text-cache construction.

Beyond the frozen backbone, stored experts and routing statistics require $\mathcal{O}(kP+kD^2)$ space, since the implementation retains a dense covariance for each task. The inference bank itself contains only the task means and the shared precision matrix, requiring $\mathcal{O}(kD+D^2)$ space. The evaluation text cache adds $\mathcal{O}(kC_{\mathrm{seen}}D)$ space. During adaptation, the current anchor set occupies $\mathcal{O}(M(p+D+C_{\mathrm{all}}))$ space when storing the synthetic images with $p$ input values each, their embeddings, and their logits.

\section{Experiments}\label{sec:experiments}
This section outlines our numerical study encompassing main numerical results in the benchmark SFCDCL problems, comparisons with state-of-the-art algorithms, ablation studies, robustness analyses and t-sne analyses.
\subsection{Datasets}
We use 21 cross-domain continual learning problems generated from 4 datasets to numerically validate the advantage of OSA-VLM: 1) the Office 31 dataset \cite{Saenko2010AdaptingVC} possesses three domains: Amazon (A), DSLR (D), Webcam (W) with 4652 natural images. The CDCL problem is constructed by pairing two domains as the source and target domains and by creating 5 disjoint tasks where each task is supported by 6 classes of the total 31 classes. The last task consists of 7 classes; 2) the office-home dataset \cite{Venkateswara2017DeepHN} comprises four domains: Artistic Image (Ar), Clip Art (Cl), Product Images (Pr), and Real-World Images (Rw). Each domain features 65 classes split into 13 disjoint tasks where each task consists of 5 classes; 3) the VisDA 2017 dataset \cite{Peng2017VisDATV} features a source domain of the synthetic 2D rendering of 3D models from different angles and lighting conditions. The target domain consists of real images, leading to the synthetic $\rightarrow$ real problem. Each domain carries 12 classes leading to 4 tasks with 3 classes of each task; 4) the DomainNet dataset \cite{DomainNet} constitutes a large-scale problem with a total of 345 classes and 6 domains: clipart (clp), infographics (inf), painting (pnt), quickdraw (qdr), real (rel) and sketch (skt). We only focuss on two domains here, clp$\leftrightarrow$skt. The continual learning problem is induced by dividing 345 classes into 15 tasks with 23 classes of each task.

\subsection{Baseline Algorithms}
OSA-VLM is compared against 14 recently published algorithms: REFEREE \cite{Furqon2025SourceFreeCC} (Arxiv, 2025), CLAMP \cite{Weng2024CrossDomainCL} (Information Sciences, 2024), CDCL \cite{VinciusdeCarvalho2024TowardsCC} (ICDE, 2024), LWF \cite{Li2016LearningWF} (IEEE TPAMI, 2016) SI \cite{Zenke2017ContinualLT} (ICML, 2017), MAS \cite{aljundi2018memory} (ECCV, 2017), RWalk \cite{Chaudhry2018RiemannianWF} (ECCV, 2018), HAL \cite{Chaudhry2019UsingHT} (AAAI, 2021), AGLA \cite{Masum2023AssessorGuidedLF} (Information Sciences, 2023), ICARL \cite{Rebuffi2016iCaRLIC} (CVPR, 2016), DANN \cite{Ganin2015DomainAdversarialTO} (JMLR, 2015), IL2M \cite{Belouadah2019IL2MCI} (ICCV, 2019), EEIL \cite{Castro2018EndtoEndIL} (ECCV, 2018), EWC \cite{Kirkpatrick2016OvercomingCF} (PNAS, 2016). Our numerical results are produced by two NVIDIA A5000 GPUs with 24 GB of RAM and a NVIDIA RTX 4090 GPU with 24 GB of RAM. Experiments are repeated across 5 independent runs with 5 random seeds and reported as an average of
the five numerical results. All consolidated algorithms except OSA-VLM and REFEREE enjoy the access of source domain samples whereas OSA-VLM and REFEREE are a fully source-free algorithm without any source domain samples during transfer learning processes.

\subsection{Evaluation Metrics}
All consolidated algorithms are evaluated using a standard continual learning evaluation metric, average accuracy \cite{lopez2017gradient,Chaudhry2018EfficientLL} in the unlabeled target domain. This strategy aims to analyze the domain shift problem as well as the catastrophic forgetting problem. The average accuracy $\mathcal{A}_{\mathrm{ave}}\in[0,1]$ is defined as follows:
\begin{equation}
    \mathcal{A}_{\mathrm{ave}}=\frac{1}{k}\sum_{j=1}^{k}a_{k,B_{k,j}}
\end{equation}
where $a_{k,B_{k,j}}$ refers to the accuracy of the test set of task $j$ after the model is trained with the task $k$. This implies $\mathcal{A}_{K}$ as the average accuracy after completing all tasks. On the other hand, we also use the average forgetting \cite{Chaudhry2018EfficientLL} to understand the information loss as a result of new tasks. The average forgetting metric is formalized as follows:
\begin{equation}
    \mathcal{F}_{T}=\frac{1}{T-1}\sum_{j=1}^{T-1}\max_{t\in\{j,\dots,T\}}(a_{t,j}-a_{T,j})
\end{equation}
where $a_{k,j}$ denotes the test accuracy on task $j$ after training on task $k$. A positive $\mathcal{F}_{T}$ signifies the accuracy dropped from its peak on average.

\subsection{Implementation Details}
The backbone network is the pretrained CLIP ViT-B/16 \cite{Radford2021LearningTV}, whose encoders are kept frozen apart from the differential LoRA modules. The image encoder is a ViT-B/16 vision transformer with 12 layers, hidden width 768 and 12 attention heads, which splits a $224\times224$ image into $16\times16$ patches; the output of its class token is linearly projected to the joint embedding space of dimension $D=512$. The text encoder is a 12-layer causal (masked self-attention) transformer with hidden width 512, 8 attention heads and an MLP width of 2048 (about 63M parameters), operating on the lower-cased byte-pair encoding of the prompt (vocabulary of 49,408 tokens, at most 77 tokens); the output at the end-of-text token is linearly projected to the same 512-dimensional space. Both projected features are $\ell_2$-normalized, and the class logits are their cosine similarities scaled by the fixed pretrained CLIP temperature. We use the prompt ``a photo of a [class]'' and for DomainNet, the prompts are ``a clipart drawing of a [class]'' and ``a black-and-white sketch of a [class]'', where the source model uses the prompt of the source domain and the target experts use that of the target domain. The differential LoRA has rank $r=8$ in all layers of both encoders. Images are normalized and, unless stated otherwise, resized to 256 pixels and center-cropped to $224\times224$. Classes are assigned to tasks in alphabetical order. For every class of both domains, 90\% of the images are used for training and the remaining 10\% for testing, with one random split per seed.

For every source task $\mathcal{T}_{k}^{s}$, a new differential LoRA ($\mathbf{A}_{k}=\mathbf{0}$, $\lambda_{k}=0$, a new random orthogonal $\mathbf{B}_{k}$) is trained with Eq.~(7) for 50 epochs with AdamW (learning rate $5\times10^{-4}$, weight decay $10^{-4}$, batch size 64), random resized crops and horizontal flips. The anchors of the task are then distilled through this source model: 10 synthetic images per class are initialized from Gaussian noise and optimized for 2000 iterations with Adam (learning rate 0.25, cosine schedule) toward the K-means barycenters (10 per class, or fewer when a class has fewer than 10 images, with one synthetic image per barycenter) of the source features of the class, with the cross-entropy term computed over the classes seen so far and random crops, flips and shifts applied to the synthetic images at every iteration. The anchors $\mathcal{A}_{k}$ and the source LoRA $\{\mathbf{A}_{k},\lambda_{k},\mathbf{B}_{k}\}$ are the only information passed to the target side, and the source images are not used afterwards.

When the target task $\mathcal{T}_{k}^{t}$ arrives, a new expert is added and initialized with the source LoRA of task $k$, while the experts of tasks $1,\dots,k-1$ are frozen. The expert is adapted for 50 epochs on the unlabeled target training images with batch size 32, random resized crops (scale $0.5$--$1$) and horizontal flips. In every mini-batch, each target image is paired with its nearest anchor of $\mathcal{A}_{k}$ in the feature space of the source model (Eqs.~(9)--(10)), and the expert minimizes Eq.~(14) with $\tau=2$ and $\beta=0.5$. Each step follows the SAM update of Eqs.~(12)--(13) with $\rho=0.01$ and AdamW (learning rate $2.5\times10^{-3}$, no weight decay) and only $\mathbf{A}_{k}$ and $\lambda_{k}$ of both encoders are trainable. After the adaptation, the mean $\boldsymbol{\mu}_{k}$ and the Ledoit--Wolf covariance $\boldsymbol{\Sigma}_{k}$ of the frozen CLIP features of the (center-cropped) target training images are added to the routing bank, and $\boldsymbol{\Sigma}_{\mathrm{sh}}$ is updated with Eq.~(19). No target label is used in any of these steps.

After every task, the model is evaluated on the test images of all tasks seen so far without task identifiers: the frozen CLIP feature of a test image selects the expert with Eq.~(20), and the class is predicted among the classes of that expert's task with Eq.~(21).

\subsection{Numerical Results}
\begin{figure}[!htb]
\centering
\includegraphics[width=\textwidth]{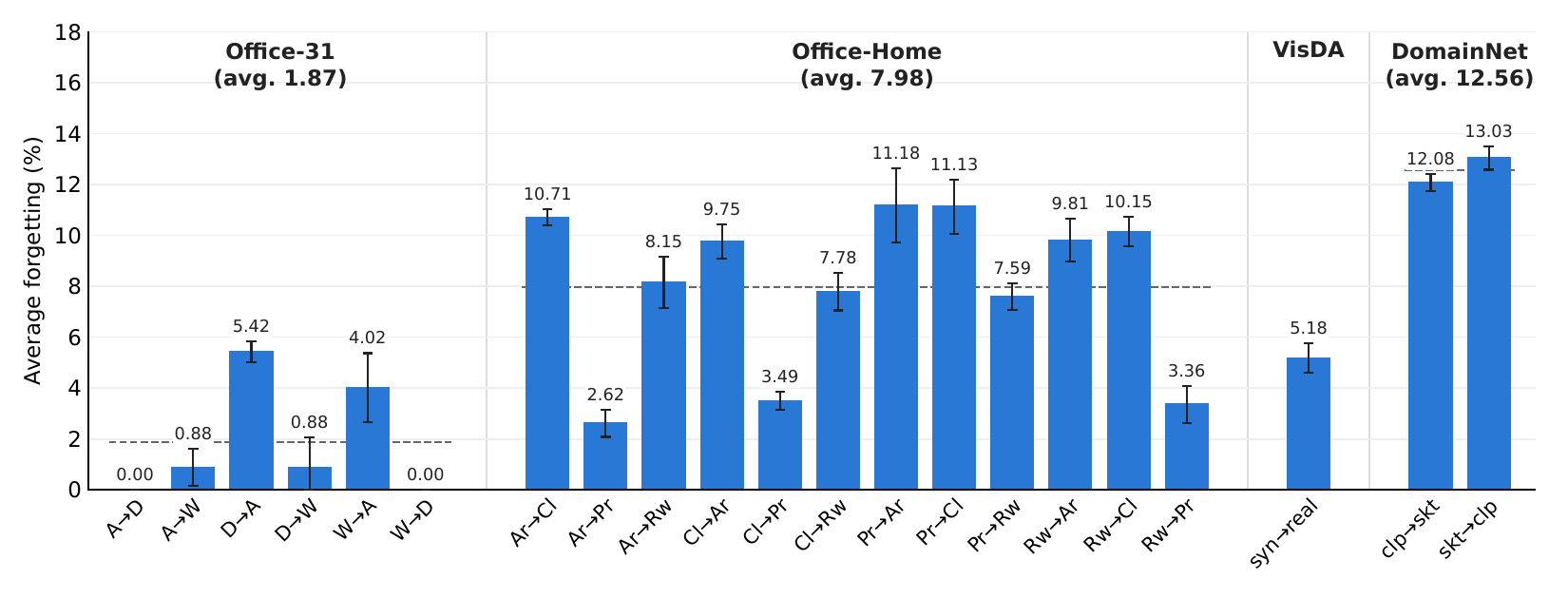}
\caption{Average forgetting (\%) of OSA-VLM per domain pair; lower is better. Forgetting of a task is its best accuracy minus its accuracy after the last task, averaged over all tasks but the last. Bars: mean over five seeds; error bars: standard deviation; dashed lines: average over the domain pairs of the dataset.}
\label{fig:forgetting}
\end{figure}

The advantage of OSA-VLM is clearly seen in the office-31 dataset where it outperforms REFEREE with almost $3\%$ gap as reported in Table \ref{tab:office31}. Our algorithm is also superior compared to REFEREE which happens to be in the second place in the Office-home dataset with almost $15\%$ margin as presented in Table \ref{tab:officehome}. Table \ref{tab:domainnet} reports numerical results of consolidated algorithms in the DomainNet dataset. It is perceived that OSA-VLM beats REFEREE with over $20\%$ gap. Last but not least, OSA-VLM ranks second behind REFEREE in the VisDA dataset (Table \ref{tab:visda}) while outperforming the remaining algorithms with a notable margin. OSA-VLM outperforms REFEREE without CLIP, i.e., under a single branch network structure. In a nutshell, OSA-VLM is capable of beating REFEREE because it handles the plasticity issue better than REFEREE having a fixed network structure which isn't sufficiently plastic to adapt to new tasks. OSA-VLM is built upon the task-specific differential LoRA concept which not only keeps pace with rapidly changing environments but also combats the attention noise problem. On the other side, the idea of anchors extracted from the dataset distillation is deemed more robust than the pseudo-labeling strategy as per REFEREE to cope with the domain-shift problem because it offers reliable references of the source domain for every target domain sample. Another advantage of OSA-VLM compared to REFEREE exists in the SAM strategy inducing flat local minima enhancing model's generalizations whereas REFEREE relies on a fully pretrained representation which might be not sufficiently discriminative for downstream tasks. Fig. \ref{fig:forgetting} depicts the average forgetting results of OSA-VLM across all cases of the four datasets. It is observed that the average forgetting of OSA-VLM is deemed low where most of which are below $13\%$.

\begin{table}[H]
\centering
\caption{Average accuracy (\%) of all learned tasks on Office-31 dataset}
\label{tab:office31}
\resizebox{\textwidth}{!}{%
\begin{tabular}{lccccccc}
\toprule
Method & A$\rightarrow$D & A$\rightarrow$W & D$\rightarrow$A & D$\rightarrow$W & W$\rightarrow$A & W$\rightarrow$D & Avg. \\
\midrule
AGLA & 55.83 $\pm$ 5.98 & 49.81 $\pm$ 3.77 & 29.61 $\pm$ 4.08 & 62.50 $\pm$ 6.02 & 31.26 $\pm$ 1.20 & 56.85 $\pm$ 5.59 & 47.64 $\pm$ 13.93 \\
CDCL & 9.68 & 10.98 & 7.02 & 27.97 & 6.73 & 28.98 & 15.23 \\
CLAMP & 84.29 $\pm$ 2.9 & 80.39 $\pm$ 2.0 & 61.37 $\pm$ 1.3 & 94.85 $\pm$ 0.3 & 59.08 $\pm$ 4.2 & 98.47 $\pm$ 2.2 & 79.74 $\pm$ 16.5 \\
DANN & 9.03 $\pm$ 1.2 & 17.77 $\pm$ 2.8 & 2.07 $\pm$ 1.1 & 4.73 $\pm$ 3.9 & 17.09 $\pm$ 2.0 & 17.88 $\pm$ 8.2 & 11.43 $\pm$ 7.1 \\
EEIL & 45.51 $\pm$ 2.3 & 41.02 $\pm$ 3.9 & 40.23 $\pm$ 5.0 & 79.21 $\pm$ 2.4 & 42.76 $\pm$ 1.9 & 86.72 $\pm$ 1.9 & 55.91 $\pm$ 21.2 \\
EWC & 15.05 $\pm$ 2.8 & 15.09 $\pm$ 1.5 & 8.67 $\pm$ 2.7 & 20.25 $\pm$ 2.3 & 14.64 $\pm$ 3.4 & 25.65 $\pm$ 3.0 & 16.56 $\pm$ 5.8 \\
HAL & 33.51 $\pm$ 1.4 & 32.55 $\pm$ 3.9 & 25.62 $\pm$ 1.7 & 62.81 $\pm$ 2.8 & 29.42 $\pm$ 3.3 & 53.52 $\pm$ 2.4 & 39.57 $\pm$ 2.58 \\
iCaRL & 47.68 $\pm$ 3.8 & 37.87 $\pm$ 1.8 & 38.77 $\pm$ 5.2 & 79.84 $\pm$ 3.6 & 42.34 $\pm$ 1.8 & 88.60 $\pm$ 1.8 & 55.85 $\pm$ 22.4 \\
IL2M & 48.12 $\pm$ 2.0 & 43.18 $\pm$ 3.3 & 39.95 $\pm$ 5.4 & 79.61 $\pm$ 2.2 & 42.84 $\pm$ 1.7 & 86.46 $\pm$ 1.6 & 56.69 $\pm$ 20.7 \\
LwF & 19.85 $\pm$ 2.1 & 18.30 $\pm$ 1.9 & 7.67 $\pm$ 2.4 & 21.18 $\pm$ 4.8 & 16.23 $\pm$ 2.3 & 27.20 $\pm$ 2.4 & 18.41 $\pm$ 6.4 \\
MAS & 15.95 $\pm$ 3.9 & 14.90 $\pm$ 1.5 & 8.67 $\pm$ 2.7 & 20.25 $\pm$ 2.3 & 14.52 $\pm$ 3.4 & 25.65 $\pm$ 3.0 & 16.66 $\pm$ 5.8 \\
RWalk & 15.95 $\pm$ 3.0 & 15.09 $\pm$ 1.5 & 8.61 $\pm$ 2.7 & 20.25 $\pm$ 2.3 & 14.64 $\pm$ 3.4 & 25.28 $\pm$ 3.0 & 16.64 $\pm$ 5.6 \\
SI & 15.59 $\pm$ 2.3 & 14.67 $\pm$ 1.9 & 8.38 $\pm$ 2.7 & 19.86 $\pm$ 2.9 & 14.91 $\pm$ 3.0 & 24.29 $\pm$ 2.3 & 16.28 $\pm$ 5.4 \\
REFEREE & 93.55 $\pm$ 2.1 & 86.65 $\pm$ 2.9 & 81.86 $\pm$ 0.9 & \textbf{99.39 $\pm$ 0.5} & 82.89 $\pm$ 0.9 & \textbf{100} & 90.72 $\pm$ 1.2 \\
\midrule
OSA-VLM (ours) & \textbf{96.44 $\pm$ 1.21} & \textbf{96.60 $\pm$ 2.25} & \textbf{83.25 $\pm$ 0.66} & 98.89 $\pm$ 1.25 & \textbf{82.98 $\pm$ 1.63} & 99.73 $\pm$ 0.53 & \textbf{92.98 $\pm$ 0.56} \\
\bottomrule
\end{tabular}}
\\[2pt]
{\footnotesize OSA-VLM: mean $\pm$ std over five seeds.}
\end{table}

\begin{table}[H]
\centering
\caption{Average accuracy (\%) of all learned tasks on DomainNet dataset}
\label{tab:domainnet}
\begin{tabular}{lccc}
\toprule
Method & clipart$\rightarrow$sketch & sketch$\rightarrow$clipart & Avg. \\
\midrule
CDCL & 3.49 & 2.17 & 2.83 \\
CLAMP & 12.87 & 13.67 & 13.27 \\
REFEREE & 28.70 & 36.62 & 32.66 \\
\midrule
OSA-VLM (ours) & \textbf{52.01 $\pm$ 0.28} & \textbf{56.67 $\pm$ 0.66} & \textbf{54.34} \\
\bottomrule
\end{tabular}
\\[2pt]
{\footnotesize OSA-VLM: mean $\pm$ std over five seeds; Avg.\ is the mean of the two pairs.}
\end{table}

\begin{table}[H]
\centering
\caption{Average accuracy (\%) of all learned tasks on VisDA dataset}
\label{tab:visda}
\begin{tabular}{lc}
\toprule
Method & synthetic$\rightarrow$real \\
\midrule
AGLA & 25.8 $\pm$ 2.7 \\
CDCL & 10.16 \\
CLAMP & 30.71 $\pm$ 1.8 \\
DANN & 16.16 $\pm$ 0.1 \\
EEIL & 15.99 $\pm$ 1.8 \\
EWC & 12.65 $\pm$ 3.5 \\
HAL & 16.87 $\pm$ 1.6 \\
iCaRL & 15.67 $\pm$ 1.7 \\
IL2M & 19.58 $\pm$ 1.4 \\
LwF & 13.10 $\pm$ 1.2 \\
MAS & 13.45 $\pm$ 1.0 \\
RWalk & 13.91 $\pm$ 1.7 \\
SI & 13.40 $\pm$ 2.1 \\
REFEREE & \textbf{85.12 $\pm$ 0.4} \\
REFEREE (w/o CLIP) & 68.60 $\pm$ 0.4 \\
\midrule
OSA-VLM (ours) & 79.40 $\pm$ 1.48 \\
\bottomrule
\end{tabular}
\\[2pt]
{\footnotesize OSA-VLM: mean $\pm$ std over five seeds.}
\end{table}

\begin{table}[H]
\centering
\caption{Average accuracy (\%) of all learned tasks on Office-Home dataset}
\label{tab:officehome}
\resizebox{\textwidth}{!}{%
\begin{tabular}{lccccccccccccc}
\toprule
Method & Ar$\rightarrow$Cl & Ar$\rightarrow$Pr & Ar$\rightarrow$Rw & Cl$\rightarrow$Ar & Cl$\rightarrow$Pr & Cl$\rightarrow$Rw & Pr$\rightarrow$Ar & Pr$\rightarrow$Cl & Pr$\rightarrow$Rw & Rw$\rightarrow$Ar & Rw$\rightarrow$Cl & Rw$\rightarrow$Pr & Avg. \\
\midrule
AGLA & 18.58 $\pm$ 1.5 & 29.89 $\pm$ 2.1 & 34.20 $\pm$ 4.0 & 17.84 $\pm$ 1.5 & 23.39 $\pm$ 1.3 & 28.57 $\pm$ 2.9 & 20.02 $\pm$ 1.0 & 19.19 $\pm$ 2.3 & 32.89 $\pm$ 1.9 & 28.67 $\pm$ 5.4 & 20.61 $\pm$ 3.0 & 41.17 $\pm$ 2.6 & 25.25 $\pm$ 7.5 \\
CDCL & 4.15 & 4.77 & 6.01 & 5.56 & 8.32 & 6.35 & 3.92 & 5.02 & 6.29 & 6.45 & 6.26 & 8.35 & 5.95 \\
CLAMP & 42.57 $\pm$ 0.9 & 62.20 $\pm$ 1.0 & 63.63 $\pm$ 1.7 & 38.50 $\pm$ 2.0 & 49.47 $\pm$ 1.5 & 49.92 $\pm$ 0.9 & 40.63 $\pm$ 3.1 & 40.45 $\pm$ 1.0 & 55.29 $\pm$ 1.9 & 54.88 $\pm$ 1.8 & 45.21 $\pm$ 1.3 & 63.18 $\pm$ 1.8 & 50.49 $\pm$ 9.3 \\
DANN & 4.03 $\pm$ 0.8 & 4.40 $\pm$ 1.1 & 5.82 $\pm$ 0.6 & 2.62 $\pm$ 3.0 & 5.00 $\pm$ 1.7 & 5.01 $\pm$ 1.8 & 4.71 $\pm$ 1.2 & 3.48 $\pm$ 1.7 & 5.82 $\pm$ 1.0 & 6.06 $\pm$ 1.4 & 4.21 $\pm$ 0.6 & 7.59 $\pm$ 0.7 & 4.90 $\pm$ 1.3 \\
EEIL & 26.70 $\pm$ 1.2 & 44.10 $\pm$ 1.9 & 52.80 $\pm$ 1.2 & 17.21 $\pm$ 1.0 & 28.64 $\pm$ 0.8 & 31.37 $\pm$ 1.2 & 28.35 $\pm$ 1.6 & 20.41 $\pm$ 0.9 & 45.52 $\pm$ 1.1 & 36.26 $\pm$ 1.6 & 25.83 $\pm$ 1.4 & 51.74 $\pm$ 0.9 & 34.08 $\pm$ 11.9 \\
EWC & 7.34 $\pm$ 1.6 & 11.68 $\pm$ 1.5 & 15.38 $\pm$ 1.4 & 5.06 $\pm$ 1.6 & 7.70 $\pm$ 0.6 & 7.51 $\pm$ 0.7 & 7.68 $\pm$ 1.4 & 6.42 $\pm$ 0.7 & 10.35 $\pm$ 0.6 & 13.78 $\pm$ 1.5 & 7.75 $\pm$ 1.8 & 13.43 $\pm$ 0.2 & 9.51 $\pm$ 3.3 \\
HAL & 10.90 $\pm$ 1.4 & 20.34 $\pm$ 1.4 & 29.51 $\pm$ 1.3 & 10.17 $\pm$ 1.7 & 13.04 $\pm$ 1.9 & 15.72 $\pm$ 1.9 & 14.77 $\pm$ 2.3 & 12.38 $\pm$ 1.6 & 26.32 $\pm$ 1.4 & 20.50 $\pm$ 2.4 & 13.34 $\pm$ 1.3 & 31.13 $\pm$ 1.0 & 18.18 $\pm$ 1.6 \\
iCaRL & 28.03 $\pm$ 1.0 & 44.93 $\pm$ 1.3 & 53.91 $\pm$ 2.1 & 19.81 $\pm$ 1.0 & 30.43 $\pm$ 2.0 & 33.11 $\pm$ 1.3 & 30.28 $\pm$ 2.1 & 23.39 $\pm$ 1.5 & 46.09 $\pm$ 2.1 & 38.72 $\pm$ 1.4 & 25.93 $\pm$ 1.4 & 52.40 $\pm$ 0.9 & 35.59 $\pm$ 11.4 \\
IL2M & 26.60 $\pm$ 1.0 & 43.82 $\pm$ 1.8 & 52.72 $\pm$ 1.1 & 18.03 $\pm$ 0.8 & 28.14 $\pm$ 1.2 & 30.85 $\pm$ 1.5 & 28.17 $\pm$ 2.5 & 20.24 $\pm$ 0.8 & 46.12 $\pm$ 1.5 & 37.52 $\pm$ 1.5 & 25.85 $\pm$ 1.8 & 52.08 $\pm$ 1.0 & 34.18 $\pm$ 12.0 \\
LwF & 8.11 $\pm$ 2.1 & 11.91 $\pm$ 1.4 & 16.20 $\pm$ 1.3 & 5.09 $\pm$ 2.6 & 8.68 $\pm$ 0.8 & 9.40 $\pm$ 1.1 & 8.30 $\pm$ 1.6 & 7.35 $\pm$ 1.2 & 12.65 $\pm$ 1.7 & 13.56 $\pm$ 1.3 & 8.51 $\pm$ 1.7 & 15.02 $\pm$ 0.7 & 10.40 $\pm$ 3.4 \\
MAS & 7.38 $\pm$ 2.1 & 11.59 $\pm$ 1.0 & 15.51 $\pm$ 2.0 & 4.69 $\pm$ 1.8 & 7.42 $\pm$ 1.1 & 7.12 $\pm$ 0.7 & 7.81 $\pm$ 1.9 & 6.44 $\pm$ 1.0 & 10.87 $\pm$ 0.7 & 14.09 $\pm$ 2.1 & 7.46 $\pm$ 1.7 & 13.37 $\pm$ 0.4 & 9.48 $\pm$ 3.5 \\
RWalk & 7.18 $\pm$ 1.8 & 11.53 $\pm$ 1.4 & 15.25 $\pm$ 1.5 & 5.15 $\pm$ 2.2 & 7.67 $\pm$ 0.6 & 7.45 $\pm$ 0.4 & 7.53 $\pm$ 1.7 & 6.54 $\pm$ 1.0 & 10.91 $\pm$ 0.6 & 13.56 $\pm$ 1.8 & 7.75 $\pm$ 1.6 & 13.53 $\pm$ 0.4 & 9.50 $\pm$ 3.3 \\
SI & 7.44 $\pm$ 1.7 & 11.15 $\pm$ 1.0 & 15.50 $\pm$ 1.4 & 4.28 $\pm$ 1.9 & 7.59 $\pm$ 0.8 & 7.05 $\pm$ 1.0 & 7.32 $\pm$ 1.2 & 6.35 $\pm$ 1.3 & 9.92 $\pm$ 1.0 & 12.85 $\pm$ 1.4 & 7.87 $\pm$ 1.8 & 13.73 $\pm$ 0.4 & 9.25 $\pm$ 3.4 \\
REFEREE & 39.17 $\pm$ 2.2 & 74.57 $\pm$ 0.9 & 82.94 $\pm$ 1.2 & 65.88 $\pm$ 2.9 & 70.74 $\pm$ 0.4 & 75.03 $\pm$ 1.4 & 60.32 $\pm$ 2.5 & 30.26 $\pm$ 1.2 & 80.94 $\pm$ 1.3 & 64.76 $\pm$ 1.9 & 33.84 $\pm$ 1.7 & 77.22 $\pm$ 1.3 & 62.97 $\pm$ 1.6 \\
\midrule
OSA-VLM (ours) & \textbf{63.63 $\pm$ 1.90} & \textbf{90.62 $\pm$ 1.24} & \textbf{83.50 $\pm$ 0.95} & \textbf{74.50 $\pm$ 1.71} & \textbf{90.94 $\pm$ 0.39} & \textbf{83.88 $\pm$ 0.77} & \textbf{69.29 $\pm$ 2.66} & \textbf{64.03 $\pm$ 1.38} & \textbf{83.41 $\pm$ 1.61} & \textbf{73.31 $\pm$ 1.51} & \textbf{64.73 $\pm$ 2.50} & \textbf{90.31 $\pm$ 0.93} & \textbf{77.68 $\pm$ 0.44} \\
\bottomrule
\end{tabular}}
\\[2pt]
{\footnotesize OSA-VLM: mean $\pm$ std over five seeds (per pair and Avg.).}
\end{table}

\begin{table}[H]
\centering
\caption{Average accuracy (\%) of OSA-VLM and of the oracle task with prediction among all seen classes}
\label{tab:taskid}
\resizebox{\textwidth}{!}{%
\begin{tabular}{lcccccc}
\toprule
Setting & Task ID at test & Expert & Office-31 & Office-Home & VisDA & DomainNet \\
\midrule
OSA-VLM (ours) & no & routed, Eq.~(20) & 92.98 $\pm$ 0.56 & 77.68 $\pm$ 0.44 & 79.40 $\pm$ 1.48 & 54.34 $\pm$ 0.26 \\
Oracle task (all seen classes) & yes & true task & 91.58 $\pm$ 0.92 & 86.80 $\pm$ 0.50 & 83.93 $\pm$ 3.92 & 80.57 $\pm$ 0.33 \\
\bottomrule
\end{tabular}}
\\[2pt]
{\footnotesize Average over the domain pairs of each dataset after the last task; mean $\pm$ std over five seeds (std of the per-seed average). OSA-VLM: class-incremental setting, the routed expert predicts among the classes of its task. Oracle task: the expert of the true task predicts among all classes seen so far; it uses the task identifier, which is not available in the SFCDCL setting, and is reported for analysis only.}
\end{table}

\subsection{Ablation Study}
This subsection elaborates our ablation study of OSA-VLM in the office31 dataset across 5 random seeds where our numerical results are reported in Table \ref{tab:ablation} for the average accuracy and Table \ref{tab:ablation_forgetting} for the average forgetting. Our analysis begins with the naive version of OSA-VLM with the absence of the zero shot loss, SAM and differential LoRA. It is seen that this configuration results in $0.7\%$ drop in performance compared to the full version of OSA-VLM while attaining the same level of forgetting. This figure slightly improves with the integration of the zero shot loss while experiencing reduction of the average forgetting. Similar pattern is observed when adding the SAM. Although the use of differential LoRA slightly harms the average accuracy compared to the use of ordinary LoRA, it is compensated with the reduction of the average forgetting. In addition, the use of zero shot loss and SAM without the differential LoRA drops the average accuracy. The application of the zero-shot loss and differential LoRA with the absence of SAM increases the average accuracy marginally but it comes with the cost of high standard deviation. The use of the SAM and differential LoRA without the zero shot loss brings down the average accuracy while decreasing the average forgetting. This finding should be carefully interpreted because the office31 dataset is deemed too simple where the absence of a component doesn't sufficiently hurt the performance of OSA-VLM. Our ablation study is continued in the office-home dataset having more classes and tasks than the office31 dataset.

Table \ref{tab:ablation_oh} and \ref{tab:ablation_forgetting_oh} exhibit the average accuracy and forgetting of OSA-VLM under different configurations in the office home problem. It is evident that the absence of all learning components, namely the zero shot loss, the differential LoRA and the SAM, lead to significant performance deterioration. The average accuracy of OSA-VLM decreases by around $\sim 2\%$. Note that OSA-VLM is constructed under the ordinary LoRA when removing the differential LoRA component. The integration of zero-shot loss brings positive contribution where the average accuracy increases by almost $\sim 1\%$. This pattern is akin to with the introduction of SAM and differential LoRA. Compared to the full configuration, the absence of zero-shot loss hurts the average accuracy and average forgetting while the removal of SAM with the use of differential LoRA and zero shot loss slightly reduces the average accuracy. The absence of differential LoRA with the presence of the SAM and the zero shot loss doesn't affect too much to the average accuracy and the average forgetting. This finding should be interpreted carefully because the use of differential LoRA improves the performance of the lowest baseline.

\begin{table}[H]
\centering
\caption{Ablation on OSA-VLM components (Office-31)}
\label{tab:ablation}
\resizebox{\textwidth}{!}{%
\begin{tabular}{ccc ccccccc}
\toprule
$\mathcal{L}_{\mathrm{ZS}}$ & SAM & Differential LoRA & A$\rightarrow$D & A$\rightarrow$W & D$\rightarrow$A & D$\rightarrow$W & W$\rightarrow$A & W$\rightarrow$D & Avg. (\%) \\
\midrule
\checkmark & \checkmark & \checkmark & 96.44 $\pm$ 1.21 & 96.60 $\pm$ 2.25 & 83.25 $\pm$ 0.66 & 98.89 $\pm$ 1.25 & 82.98 $\pm$ 1.63 & 99.73 $\pm$ 0.53 & 92.98 $\pm$ 0.56 \\
 & \checkmark & \checkmark & 96.17 $\pm$ 2.62 & 96.03 $\pm$ 2.34 & 82.09 $\pm$ 1.20 & 98.47 $\pm$ 1.12 & 82.12 $\pm$ 1.73 & 99.47 $\pm$ 0.65 & 92.39 $\pm$ 0.80 \\
\checkmark &  & \checkmark & 97.50 $\pm$ 1.34 & 96.71 $\pm$ 2.89 & 83.15 $\pm$ 1.25 & 98.66 $\pm$ 1.12 & 82.97 $\pm$ 1.50 & 99.37 $\pm$ 0.79 & 93.06 $\pm$ 0.67 \\
\checkmark & \checkmark &  & 97.50 $\pm$ 2.11 & 96.73 $\pm$ 1.81 & 83.72 $\pm$ 0.89 & 98.45 $\pm$ 1.17 & 82.52 $\pm$ 3.68 & 98.74 $\pm$ 1.19 & 92.94 $\pm$ 0.48 \\
 &  & \checkmark & 95.98 $\pm$ 1.96 & 94.50 $\pm$ 1.63 & 81.62 $\pm$ 0.57 & 98.68 $\pm$ 1.08 & 81.81 $\pm$ 1.97 & 98.47 $\pm$ 1.01 & 91.84 $\pm$ 0.66 \\
 & \checkmark &  & 97.07 $\pm$ 1.31 & 94.93 $\pm$ 1.22 & 81.58 $\pm$ 1.26 & 98.49 $\pm$ 1.61 & 82.12 $\pm$ 1.47 & 99.73 $\pm$ 0.53 & 92.32 $\pm$ 0.55 \\
\checkmark &  &  & 96.07 $\pm$ 1.46 & 97.87 $\pm$ 1.47 & 82.65 $\pm$ 1.17 & 98.66 $\pm$ 0.87 & 82.79 $\pm$ 1.24 & 99.37 $\pm$ 0.79 & 92.90 $\pm$ 0.40 \\
 &  &  & 96.70 $\pm$ 2.37 & 94.99 $\pm$ 1.77 & 81.67 $\pm$ 0.47 & 98.89 $\pm$ 0.75 & 81.89 $\pm$ 1.70 & 99.37 $\pm$ 0.79 & 92.25 $\pm$ 0.56 \\
\bottomrule
\end{tabular}}
\\[2pt]
{\footnotesize Mean $\pm$ std over five seeds (per pair and Avg.).}
\end{table}

\begin{table}[H]
\centering
\caption{Average forgetting (\%) of the ablation settings per domain pair (Office-31)}
\label{tab:ablation_forgetting}
\resizebox{\textwidth}{!}{%
\begin{tabular}{ccc ccccccc}
\toprule
$\mathcal{L}_{\mathrm{ZS}}$ & SAM & Differential LoRA & A$\rightarrow$D & A$\rightarrow$W & D$\rightarrow$A & D$\rightarrow$W & W$\rightarrow$A & W$\rightarrow$D & Avg. (\%) \\
\midrule
\checkmark & \checkmark & \checkmark & 0.00 $\pm$ 0.00 & 0.88 $\pm$ 0.72 & 5.42 $\pm$ 0.41 & 0.88 $\pm$ 1.18 & 4.02 $\pm$ 1.35 & 0.00 $\pm$ 0.00 & 1.87 $\pm$ 0.47 \\
 & \checkmark & \checkmark & 0.00 $\pm$ 0.00 & 0.59 $\pm$ 0.72 & 4.85 $\pm$ 0.58 & 0.88 $\pm$ 1.18 & 4.01 $\pm$ 0.89 & 0.00 $\pm$ 0.00 & 1.72 $\pm$ 0.35 \\
\checkmark &  & \checkmark & 0.00 $\pm$ 0.00 & 0.88 $\pm$ 0.72 & 5.44 $\pm$ 0.34 & 0.88 $\pm$ 1.18 & 4.22 $\pm$ 1.28 & 0.00 $\pm$ 0.00 & 1.90 $\pm$ 0.41 \\
\checkmark & \checkmark &  & 0.00 $\pm$ 0.00 & 0.88 $\pm$ 0.72 & 5.27 $\pm$ 0.55 & 0.88 $\pm$ 1.18 & 4.21 $\pm$ 1.28 & 0.00 $\pm$ 0.00 & 1.87 $\pm$ 0.48 \\
 &  & \checkmark & 0.00 $\pm$ 0.00 & 0.88 $\pm$ 0.72 & 4.85 $\pm$ 0.34 & 0.88 $\pm$ 1.18 & 4.38 $\pm$ 0.89 & 0.00 $\pm$ 0.00 & 1.83 $\pm$ 0.38 \\
 & \checkmark &  & 0.00 $\pm$ 0.00 & 0.88 $\pm$ 0.72 & 4.65 $\pm$ 0.46 & 0.88 $\pm$ 1.18 & 4.37 $\pm$ 1.05 & 0.00 $\pm$ 0.00 & 1.80 $\pm$ 0.42 \\
\checkmark &  &  & 0.00 $\pm$ 0.00 & 0.88 $\pm$ 0.72 & 4.76 $\pm$ 0.75 & 0.88 $\pm$ 1.18 & 4.01 $\pm$ 0.93 & 0.00 $\pm$ 0.00 & 1.75 $\pm$ 0.42 \\
 &  &  & 0.00 $\pm$ 0.00 & 0.88 $\pm$ 0.72 & 4.75 $\pm$ 0.62 & 0.88 $\pm$ 1.18 & 4.56 $\pm$ 1.03 & 0.00 $\pm$ 0.00 & 1.85 $\pm$ 0.42 \\
\bottomrule
\end{tabular}}
\\[2pt]
{\footnotesize Mean $\pm$ std over five seeds; lower is better. Forgetting of a task is its best accuracy minus its accuracy after the last task, averaged over all tasks but the last.}
\end{table}

\begin{table}[H]
\centering
\caption{Ablation on OSA-VLM components (Office-Home)}
\label{tab:ablation_oh}
\resizebox{\textwidth}{!}{%
\begin{tabular}{ccc ccccccccccccc}
\toprule
$\mathcal{L}_{\mathrm{ZS}}$ & SAM & Differential LoRA & Ar$\rightarrow$Cl & Ar$\rightarrow$Pr & Ar$\rightarrow$Rw & Cl$\rightarrow$Ar & Cl$\rightarrow$Pr & Cl$\rightarrow$Rw & Pr$\rightarrow$Ar & Pr$\rightarrow$Cl & Pr$\rightarrow$Rw & Rw$\rightarrow$Ar & Rw$\rightarrow$Cl & Rw$\rightarrow$Pr & Avg. (\%) \\
\midrule
\checkmark & \checkmark & \checkmark & 64.07 $\pm$ 2.33 & 90.91 $\pm$ 1.29 & 84.15 $\pm$ 0.57 & 74.89 $\pm$ 1.87 & 90.99 $\pm$ 0.40 & 83.89 $\pm$ 0.97 & 68.65 $\pm$ 3.26 & 63.71 $\pm$ 1.39 & 83.35 $\pm$ 0.90 & 72.90 $\pm$ 1.06 & 64.90 $\pm$ 2.86 & 90.49 $\pm$ 1.15 & 77.74 $\pm$ 0.51 \\
 & \checkmark & \checkmark & 61.81 $\pm$ 1.99 & 86.78 $\pm$ 1.68 & 83.35 $\pm$ 1.12 & 74.02 $\pm$ 1.36 & 90.43 $\pm$ 0.62 & 82.89 $\pm$ 0.65 & 67.06 $\pm$ 3.35 & 63.10 $\pm$ 0.70 & 82.74 $\pm$ 0.18 & 71.57 $\pm$ 1.01 & 64.23 $\pm$ 3.09 & 90.54 $\pm$ 1.33 & 76.54 $\pm$ 0.34 \\
\checkmark &  & \checkmark & 63.47 $\pm$ 2.17 & 90.39 $\pm$ 0.77 & 83.70 $\pm$ 0.50 & 75.05 $\pm$ 1.45 & 90.81 $\pm$ 0.85 & 83.09 $\pm$ 0.75 & 69.45 $\pm$ 2.21 & 64.15 $\pm$ 0.37 & 82.71 $\pm$ 0.12 & 72.38 $\pm$ 1.37 & 65.32 $\pm$ 2.15 & 90.48 $\pm$ 0.76 & 77.58 $\pm$ 0.42 \\
\checkmark & \checkmark &  & 64.18 $\pm$ 1.84 & 89.71 $\pm$ 0.77 & 83.75 $\pm$ 0.76 & 75.42 $\pm$ 0.79 & 90.44 $\pm$ 0.72 & 83.75 $\pm$ 0.65 & 70.41 $\pm$ 3.10 & 64.13 $\pm$ 0.63 & 82.39 $\pm$ 0.01 & 71.94 $\pm$ 1.02 & 65.93 $\pm$ 1.70 & 90.79 $\pm$ 0.90 & 77.74 $\pm$ 0.30 \\
 &  & \checkmark & 61.58 $\pm$ 1.48 & 86.39 $\pm$ 1.57 & 82.92 $\pm$ 0.61 & 74.90 $\pm$ 2.15 & 90.26 $\pm$ 0.48 & 82.05 $\pm$ 0.94 & 68.96 $\pm$ 2.27 & 62.50 $\pm$ 0.84 & 83.05 $\pm$ 0.27 & 71.21 $\pm$ 1.48 & 63.71 $\pm$ 3.19 & 90.71 $\pm$ 1.42 & 76.52 $\pm$ 0.27 \\
 & \checkmark &  & 61.81 $\pm$ 2.46 & 87.17 $\pm$ 1.36 & 82.83 $\pm$ 0.74 & 74.88 $\pm$ 1.54 & 90.16 $\pm$ 0.89 & 83.30 $\pm$ 0.64 & 68.38 $\pm$ 2.96 & 63.06 $\pm$ 1.59 & 82.58 $\pm$ 0.91 & 71.15 $\pm$ 1.89 & 65.03 $\pm$ 2.12 & 91.29 $\pm$ 1.63 & 76.80 $\pm$ 0.42 \\
\checkmark &  &  & 63.28 $\pm$ 2.93 & 89.62 $\pm$ 1.01 & 83.56 $\pm$ 1.81 & 74.32 $\pm$ 1.13 & 90.64 $\pm$ 0.66 & 83.40 $\pm$ 0.45 & 68.86 $\pm$ 3.31 & 64.44 $\pm$ 1.15 & 82.64 $\pm$ 0.91 & 70.93 $\pm$ 1.24 & 64.86 $\pm$ 2.10 & 89.48 $\pm$ 2.00 & 77.17 $\pm$ 0.65 \\
 &  &  & 60.88 $\pm$ 1.42 & 84.88 $\pm$ 3.39 & 82.39 $\pm$ 0.76 & 74.04 $\pm$ 1.70 & 89.76 $\pm$ 0.43 & 82.65 $\pm$ 1.26 & 69.02 $\pm$ 4.16 & 62.68 $\pm$ 0.84 & 82.28 $\pm$ 0.48 & 72.35 $\pm$ 1.02 & 63.27 $\pm$ 2.47 & 90.13 $\pm$ 1.65 & 76.19 $\pm$ 0.77 \\
\bottomrule
\end{tabular}}
\\[2pt]
{\footnotesize Mean $\pm$ std over seeds 0--2 (per pair and Avg.). First row: main experiment.}
\end{table}

\begin{table}[H]
\centering
\caption{Average forgetting (\%) of the ablation settings per domain pair (Office-Home)}
\label{tab:ablation_forgetting_oh}
\resizebox{\textwidth}{!}{%
\begin{tabular}{ccc ccccccccccccc}
\toprule
$\mathcal{L}_{\mathrm{ZS}}$ & SAM & Differential LoRA & Ar$\rightarrow$Cl & Ar$\rightarrow$Pr & Ar$\rightarrow$Rw & Cl$\rightarrow$Ar & Cl$\rightarrow$Pr & Cl$\rightarrow$Rw & Pr$\rightarrow$Ar & Pr$\rightarrow$Cl & Pr$\rightarrow$Rw & Rw$\rightarrow$Ar & Rw$\rightarrow$Cl & Rw$\rightarrow$Pr & Avg. (\%) \\
\midrule
\checkmark & \checkmark & \checkmark & 10.76 $\pm$ 0.40 & 2.54 $\pm$ 0.62 & 8.07 $\pm$ 1.00 & 9.55 $\pm$ 0.77 & 3.73 $\pm$ 0.23 & 7.38 $\pm$ 0.29 & 10.57 $\pm$ 1.11 & 11.58 $\pm$ 1.18 & 7.81 $\pm$ 0.55 & 9.32 $\pm$ 0.43 & 10.27 $\pm$ 0.61 & 3.76 $\pm$ 0.58 & 7.95 $\pm$ 0.13 \\
 & \checkmark & \checkmark & 10.70 $\pm$ 0.93 & 2.43 $\pm$ 0.53 & 8.26 $\pm$ 1.46 & 8.64 $\pm$ 0.43 & 3.69 $\pm$ 0.33 & 7.49 $\pm$ 0.42 & 10.51 $\pm$ 1.58 & 11.37 $\pm$ 0.93 & 8.11 $\pm$ 0.57 & 9.43 $\pm$ 0.54 & 9.53 $\pm$ 0.16 & 3.41 $\pm$ 0.17 & 7.80 $\pm$ 0.17 \\
\checkmark &  & \checkmark & 10.52 $\pm$ 0.57 & 2.56 $\pm$ 0.43 & 7.74 $\pm$ 1.62 & 8.82 $\pm$ 0.33 & 3.68 $\pm$ 0.43 & 7.29 $\pm$ 0.30 & 10.82 $\pm$ 1.74 & 11.13 $\pm$ 0.97 & 7.57 $\pm$ 0.09 & 9.45 $\pm$ 0.36 & 9.85 $\pm$ 0.27 & 3.45 $\pm$ 0.52 & 7.74 $\pm$ 0.13 \\
\checkmark & \checkmark &  & 11.10 $\pm$ 0.65 & 2.64 $\pm$ 0.64 & 8.24 $\pm$ 1.18 & 9.61 $\pm$ 0.50 & 3.75 $\pm$ 0.41 & 7.46 $\pm$ 0.08 & 10.22 $\pm$ 1.10 & 11.66 $\pm$ 0.73 & 7.61 $\pm$ 0.47 & 9.26 $\pm$ 0.60 & 9.72 $\pm$ 0.06 & 3.22 $\pm$ 0.47 & 7.87 $\pm$ 0.22 \\
 &  & \checkmark & 10.55 $\pm$ 0.54 & 2.55 $\pm$ 0.42 & 8.05 $\pm$ 1.49 & 8.22 $\pm$ 0.67 & 3.37 $\pm$ 0.25 & 7.12 $\pm$ 0.05 & 9.51 $\pm$ 1.58 & 11.87 $\pm$ 1.18 & 7.94 $\pm$ 0.68 & 9.20 $\pm$ 0.10 & 8.68 $\pm$ 1.01 & 3.68 $\pm$ 0.51 & 7.56 $\pm$ 0.31 \\
 & \checkmark &  & 10.08 $\pm$ 0.64 & 2.57 $\pm$ 0.53 & 7.93 $\pm$ 1.69 & 8.85 $\pm$ 0.49 & 3.83 $\pm$ 0.32 & 7.23 $\pm$ 0.24 & 10.20 $\pm$ 2.56 & 11.14 $\pm$ 0.62 & 7.79 $\pm$ 0.38 & 9.16 $\pm$ 0.32 & 9.29 $\pm$ 0.43 & 3.61 $\pm$ 0.53 & 7.64 $\pm$ 0.20 \\
\checkmark &  &  & 10.80 $\pm$ 0.47 & 2.63 $\pm$ 0.63 & 8.05 $\pm$ 1.70 & 8.60 $\pm$ 0.73 & 3.68 $\pm$ 0.25 & 7.05 $\pm$ 0.31 & 10.70 $\pm$ 1.46 & 11.29 $\pm$ 1.15 & 7.69 $\pm$ 0.45 & 9.43 $\pm$ 0.64 & 9.59 $\pm$ 0.38 & 3.46 $\pm$ 0.25 & 7.75 $\pm$ 0.23 \\
 &  &  & 10.49 $\pm$ 0.56 & 2.48 $\pm$ 0.62 & 8.02 $\pm$ 1.36 & 8.17 $\pm$ 0.94 & 3.44 $\pm$ 0.42 & 6.94 $\pm$ 0.41 & 9.84 $\pm$ 1.58 & 11.32 $\pm$ 0.78 & 7.80 $\pm$ 0.76 & 9.13 $\pm$ 0.38 & 9.46 $\pm$ 0.31 & 3.51 $\pm$ 0.44 & 7.55 $\pm$ 0.31 \\
\bottomrule
\end{tabular}}
\\[2pt]
{\footnotesize Mean $\pm$ std over the same seeds as Table~\ref{tab:ablation_oh}; lower is better. Forgetting of a task is its best accuracy minus its accuracy after the last task, averaged over all tasks but the last.}
\end{table}

\subsection{Robustness Analysis}
This subsection discusses the robustness of OSA-VLM against variations of hyper-parameters, $\rho,\beta$ , as presented in Table \ref{tab:robustness}. This test is done in the office31 dataset across 3 random seeds. It is observed that the accuracy of our algorithm improves as the increase of $\beta,\rho$. This implies the significance of the SAM and the zero-shot loss function to the performance of OSA-VLM. On the other hand, the average forgetting decreases as the increase of the SAM radius $\rho$ and the zero-shot loss coefficient $\beta$.

\begin{table}[H]
\centering
\caption{Robustness to the hyper-parameters: average accuracy and forgetting (Office-31, seeds 0--2). Default values in bold.}
\label{tab:robustness}
\begin{tabular}{lcccc}
\toprule
SAM radius $\rho$ & 0.005 & \textbf{0.01} & 0.02 & 0.05 \\
Accuracy (\%) $\uparrow$ & 92.57 $\pm$ 0.64 & 92.60 $\pm$ 0.37 & 92.93 $\pm$ 0.31 & 92.91 $\pm$ 0.52 \\
Forgetting (\%) $\downarrow$ & 2.14 $\pm$ 0.63 & 2.04 $\pm$ 0.54 & 2.09 $\pm$ 0.55 & 2.05 $\pm$ 0.58 \\
\midrule
Weight $\beta$ of $\mathcal{L}_{\mathrm{ZS}}$ & 0.1 & 0.25 & \textbf{0.5} & 1.0 \\
Accuracy (\%) $\uparrow$ & 92.03 $\pm$ 0.62 & 92.36 $\pm$ 0.49 & 92.60 $\pm$ 0.37 & 93.33 $\pm$ 0.47 \\
Forgetting (\%) $\downarrow$ & 2.02 $\pm$ 0.53 & 1.89 $\pm$ 0.54 & 2.04 $\pm$ 0.54 & 1.94 $\pm$ 0.48 \\
\bottomrule
\end{tabular}
\\[2pt]
{\footnotesize Mean $\pm$ std over seeds 0--2. Forgetting of a task is its best accuracy minus its accuracy after the last task, averaged over all tasks but the last and over the six domain pairs.}
\end{table}

\subsection{Expert Routing Policy}
This subsection studies the performance of our algorithm with the use of oracle. Our numerical results across 4 datasets are reported in Table \ref{tab:taskid}. It is observed that OSA-VLM doesn't yet achieve its full potential. Its accuracies boost by  $4\%$ in the visda dataset, $26\%$ in the domainnet dataset and $9\%$ in the office-home dataset respectively using the oracle. The performance with oracle slightly worsens in the office31 dataset. In other words, the non-parametric expert routing mechanism is rather unreliable and hinders the performance of OSA-VLM. The performance of OSA-VLM significantly improves when selecting the correct differential LoRA parameters. That is, the overall predictive performance is heavily linked to the accuracy of task ID classifications.

\subsection{Analysis of Expert Fusion}\label{sec:fused}
A potential issue of OSA-VLM lies in the scalability issue because it is crafted under task-specific LoRA experts which linearly grows as the number of incoming tasks. Here, we expand OSA-VLM with the idea of expert fusion where all tasks share a single differential LoRA. In every query and value projection of both encoders, the LoRA experts of the finished tasks are fused into a fixed-size buffer and only the current task $k$ owns a trainable slot:
\begin{equation}
    g_{\psi_{l}}(\mathbf{H})+\Big(\sum_{j=1}^{k-1}\mu_{j}^{l}\mathbf{A}_{j}^{l}\mathbf{B}_{j}^{l}\Big)\mathbf{H}+\mu_{k}^{l}\mathbf{A}_{k}^{l}\mathbf{B}_{k}^{l}\mathbf{H}
\end{equation}
where $\mu_{k}^{l}$ is a trainable scaling factor of task $k$ in the $l$-th layer, shared by the projections $\mathbf{Q}_{1},\mathbf{Q}_{2},\mathbf{V}$ and initialized from $\mathcal{U}(0.5,1.5)$. The slot $\mathbf{A}_{k}$ is initialized from the source LoRA of task $k$ and $\mathbf{B}_{k}$ is the frozen random orthogonal matrix of Eq.~(6). Once task $k$ is finished, the slot is added to the buffer, so that the memory stays constant for any number of tasks. The mixing coefficient $\lambda^{l}$ of the differential attention is shared by all tasks and set to the source value at the beginning of every task. The source side follows the same fused structure with $\mu_{j}^{l}=1$. Since a single model serves all tasks, no routing is needed and the class is predicted among all classes seen so far.

Nevertheless, this combination compromises the predictive strength of OSA-VLM because of the gradient interference problem. This issue is tackled by enforcing the gradient orthogonality \cite{Zhang2026OrthogonalKR} where the gradient is refreshed to avoid the interference problem. Before the adaptation of task $k>1$, the unlabeled target training images of task $k$ and the prompts of the classes $\mathcal{Y}_{k}$ are passed through the fused model of tasks $1,\dots,k-1$. Let $\mathbf{X}_{k}$ be the inputs collected at a projection, they are mapped by the frozen down-projection of the new task:
\begin{equation}
    \mathbf{R}_{k}=\mathbf{B}_{k}\mathbf{X}_{k}\in\mathbb{R}^{r\times n}
\end{equation}
The singular value decomposition (SVD) is carried out to extract principal components.
\begin{equation}
    \mathrm{SVD}(\mathbf{R}_{k})=\mathbf{U}_{k}\boldsymbol{\Sigma}_{k}\mathbf{V}_{k}^{\top}
\end{equation}
where $\mathbf{U}_{k}\in\mathbb{R}^{r\times r}$ and the singular values of $\boldsymbol{\Sigma}_{k}$ follow descending orders. The rank $p$ is the smallest number satisfying
\begin{equation}
    \|(\mathbf{R}_{k})_{p}\|_{F}^{2}\geq\epsilon\|\mathbf{R}_{k}\|_{F}^{2}
\end{equation}
where $(\mathbf{R}_{k})_{p}$ stands for the approximation with the top-$p$ singular values and $\epsilon=0.95$ is a threshold controlling the rank selection. A subspace is spanned by the first $p$ columns of the matrix $\mathbf{U}_{k}$.
\begin{equation}
    \mathbf{M}_{k}=[\mathbf{u}_{k}^{1},\cdots,\mathbf{u}_{k}^{p}]\in\mathbb{R}^{r\times p}
\end{equation}
The gradient correction is executed by first projecting it onto the subspace $\mathcal{M}_{k}$ and subtracting it to assure the orthogonality of the remaining components, i.e., the remaining gradient lies in the orthogonal complement $\mathcal{M}_{k}^{\bot}$.
\begin{equation}
(\nabla_{\mathbf{A}_{k}}\mathcal{L})^{\bot}=\nabla_{\mathbf{A}_{k}}\mathcal{L}-(\nabla_{\mathbf{A}_{k}}\mathcal{L})\mathbf{M}_{k}\mathbf{M}_{k}^{\top}
\end{equation}
The projected gradient is used both for the direction of the SAM perturbation $\boldsymbol{\epsilon}$ in Eq.~(12) and for the update at $\mathbf{A}_{k}+\boldsymbol{\epsilon}$, while $\mu_{k}^{l}$ and $\lambda^{l}$ are updated with their plain gradients. Following \cite{He2025CLLoRACL}, the scaling factors of different tasks are further encouraged to be distinct with an orthogonality loss:
\begin{equation}
    \mathcal{L}_{\mathrm{orth}}=\frac{1}{k-1}\sum_{j=1}^{k-1}\left|\frac{\boldsymbol{\mu}_{j}^{\top}\boldsymbol{\mu}_{k}}{\|\boldsymbol{\mu}_{j}\|_{2}\|\boldsymbol{\mu}_{k}\|_{2}}\right|
\end{equation}
where $\boldsymbol{\mu}_{k}=[\mu_{k}^{1},\dots,\mu_{k}^{L}]$ collects the scaling factors of task $k$ over the layers of both encoders. The fused model minimizes $\mathcal{L}_{\mathrm{task}}+\beta\mathcal{L}_{\mathrm{ZS}}+\gamma\mathcal{L}_{\mathrm{orth}}$ with $\gamma=10^{-4}$, for 30 epochs per task with AdamW (learning rate $5\times10^{-4}$ for $\mathbf{A}_{k}$ and $\lambda^{l}$, $10^{-2}$ for $\mu_{k}^{l}$), where each target image is paired with its nearest anchor in the feature space of the current fused model; the other settings are those of OSA-VLM. The gradient correction strategy also pushes the learning process toward residual subspaces beyond historical knowledge. Table \ref{tab:fused_office31} and \ref{tab:fused_officehome} exhibit our consolidated results comparing the fused model and OSA-VLM.

It is perceived from Table \ref{tab:fused_office31} and \ref{tab:fused_officehome} that the performance of OSA-VLM is significantly compromised under the expert fusion strategy, i.e., $7\%$ accuracy reduction and $5\%$ jump in the forgetting aspect in the Office 31 dataset. $15\%$ accuracy decrease and $14\%$ forgetting increase in the office home dataset. This finding signals that the orthogonality constraint doesn't suffice to mitigate the CF problem compared to the parameter isolation strategy implemented in the OSA-VLM. Another rationale is in the parameter fusion mechanism where different experts, which might possess different magnitudes, are combined by a summation weighted only with scalar factors $\mu_{j}^{l}$. Although the task-specific component leads to linear parameter growth, it is still deemed the most effective approach to combat the CF problem.

\begin{table}[H]
\centering
\caption{Fused model vs. task-specific experts: average accuracy and average forgetting (\%) on Office-31 dataset}
\label{tab:fused_office31}
\scriptsize\setlength{\tabcolsep}{4pt}
\begin{tabular*}{0.86\textwidth}{@{\extracolsep{\fill}}lccc}
\toprule
Model & A$\rightarrow$D & A$\rightarrow$W & D$\rightarrow$A \\
\midrule
\multicolumn{4}{l}{\textit{Accuracy} $\uparrow$} \\
Fused$^{\ddagger}$ & 82.55 & 83.87 & 77.26 \\
OSA-VLM (ours) & 96.44 $\pm$ 1.21 & 96.60 $\pm$ 2.25 & 83.25 $\pm$ 0.66 \\
\midrule
\multicolumn{4}{l}{\textit{Forgetting} $\downarrow$} \\
Fused$^{\ddagger}$ & 9.55 & 10.99 & 8.38 \\
OSA-VLM (ours) & 0.00 $\pm$ 0.00 & 0.88 $\pm$ 0.72 & 5.42 $\pm$ 0.41 \\
\bottomrule
\end{tabular*}
\\[6pt]
\begin{tabular*}{0.86\textwidth}{@{\extracolsep{\fill}}lcccc}
\toprule
Model & D$\rightarrow$W & W$\rightarrow$A & W$\rightarrow$D & Avg. \\
\midrule
\multicolumn{5}{l}{\textit{Accuracy} $\uparrow$} \\
Fused$^{\ddagger}$ & 94.59 & 76.86 & 98.67 & 85.63 \\
OSA-VLM (ours) & 98.89 $\pm$ 1.25 & 82.98 $\pm$ 1.63 & 99.73 $\pm$ 0.53 & 92.98 $\pm$ 0.56 \\
\midrule
\multicolumn{5}{l}{\textit{Forgetting} $\downarrow$} \\
Fused$^{\ddagger}$ & 4.26 & 8.49 & 0.00 & 6.95 \\
OSA-VLM (ours) & 0.88 $\pm$ 1.18 & 4.02 $\pm$ 1.35 & 0.00 $\pm$ 0.00 & 1.87 $\pm$ 0.47 \\
\bottomrule
\end{tabular*}
\\[2pt]
{\scriptsize Fused: one differential LoRA shared by all tasks, no routing. OSA-VLM: one expert per task selected by the Mahalanobis routing, mean $\pm$ std over five seeds. $^{\ddagger}$ One run (seed 0).}
\end{table}

\begin{table}[H]
\centering
\caption{Fused model vs. task-specific experts: average accuracy and average forgetting (\%) on Office-Home dataset}
\label{tab:fused_officehome}
\scriptsize\setlength{\tabcolsep}{4pt}
\begin{tabular*}{\textwidth}{@{\extracolsep{\fill}}lcccc}
\toprule
Model & Ar$\rightarrow$Cl & Ar$\rightarrow$Pr & Ar$\rightarrow$Rw & Cl$\rightarrow$Ar \\
\midrule
\multicolumn{5}{l}{\textit{Accuracy} $\uparrow$} \\
Fused$^{\ddagger}$ & 33.35 & 69.71 & 74.42 & 63.87 \\
OSA-VLM (ours) & 63.63 $\pm$ 1.90 & 90.62 $\pm$ 1.24 & 83.50 $\pm$ 0.95 & 74.50 $\pm$ 1.71 \\
\midrule
\multicolumn{5}{l}{\textit{Forgetting} $\downarrow$} \\
Fused$^{\ddagger}$ & 29.85 & 18.80 & 18.22 & 20.48 \\
OSA-VLM (ours) & 10.71 $\pm$ 0.32 & 2.62 $\pm$ 0.54 & 8.15 $\pm$ 1.01 & 9.75 $\pm$ 0.68 \\
\bottomrule
\end{tabular*}
\\[6pt]
\begin{tabular*}{\textwidth}{@{\extracolsep{\fill}}lcccc}
\toprule
Model & Cl$\rightarrow$Pr & Cl$\rightarrow$Rw & Pr$\rightarrow$Ar & Pr$\rightarrow$Cl \\
\midrule
\multicolumn{5}{l}{\textit{Accuracy} $\uparrow$} \\
Fused$^{\ddagger}$ & 74.18 & 73.83 & 65.76 & 40.86 \\
OSA-VLM (ours) & 90.94 $\pm$ 0.39 & 83.88 $\pm$ 0.77 & 69.29 $\pm$ 2.66 & 64.03 $\pm$ 1.38 \\
\midrule
\multicolumn{5}{l}{\textit{Forgetting} $\downarrow$} \\
Fused$^{\ddagger}$ & 19.37 & 18.94 & 14.58 & 29.59 \\
OSA-VLM (ours) & 3.49 $\pm$ 0.36 & 7.78 $\pm$ 0.73 & 11.18 $\pm$ 1.46 & 11.13 $\pm$ 1.07 \\
\bottomrule
\end{tabular*}
\\[6pt]
\begin{tabular*}{\textwidth}{@{\extracolsep{\fill}}lccccc}
\toprule
Model & Pr$\rightarrow$Rw & Rw$\rightarrow$Ar & Rw$\rightarrow$Cl & Rw$\rightarrow$Pr & Avg. \\
\midrule
\multicolumn{6}{l}{\textit{Accuracy} $\uparrow$} \\
Fused$^{\ddagger}$ & 78.11 & 60.24 & 32.26 & 73.99 & 61.72 \\
OSA-VLM (ours) & 83.41 $\pm$ 1.61 & 73.31 $\pm$ 1.51 & 64.73 $\pm$ 2.50 & 90.31 $\pm$ 0.93 & 77.68 $\pm$ 0.44 \\
\midrule
\multicolumn{6}{l}{\textit{Forgetting} $\downarrow$} \\
Fused$^{\ddagger}$ & 13.34 & 19.61 & 32.48 & 20.36 & 21.30 \\
OSA-VLM (ours) & 7.59 $\pm$ 0.51 & 9.81 $\pm$ 0.85 & 10.15 $\pm$ 0.59 & 3.36 $\pm$ 0.73 & 7.98 \\
\bottomrule
\end{tabular*}
\\[2pt]
{\scriptsize Rows as in Table~\ref{tab:fused_office31}. $^{\ddagger}$ One run (seed 0).}
\end{table}

\subsection{T-SNE Analysis}
\begin{figure}[!htb]
\centering
\includegraphics[width=\textwidth]{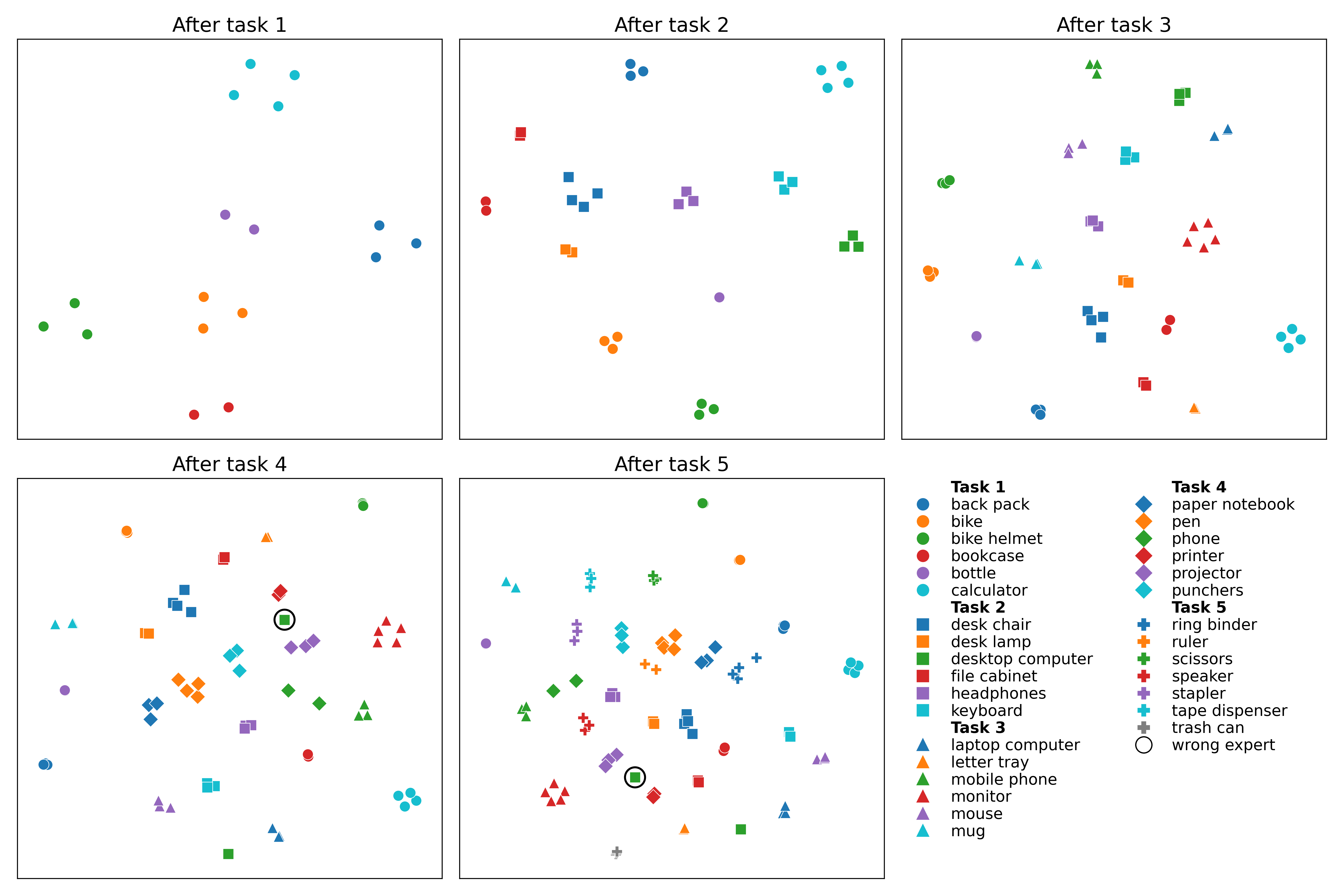}
\caption{t-SNE embeddings of the target test images of all classes seen so far (Office-31, A$\rightarrow$W, seed 0). The features are extracted by the routed expert of OSA-VLM. Markers denote tasks, colors denote the classes within a task, and a black circle marks an image routed to a wrong expert.}
\label{fig:tsne}
\end{figure}

Fig.~\ref{fig:tsne} shows the t-SNE embeddings of the target domain after each task on the A$\rightarrow$W pair of the Office-31 dataset. It is seen that OSA-VLM is capable of generating decent embedding quality where different classes are mapped onto different regions of the feature space. It is also perceived that the forgetting problem is relatively low as different tasks are projected differently in the feature space. Misclassifications occur when routing a data sample to an incorrect expert. This issue occurs because a simple non-parametric approach is applied in the expert selection mechanism. To remedy this shortcoming, a parametric approach such as those of \cite{Paeedeh2025ContinualKC} can be used to increase the routing accuracy, yet, demands more computational power and storage than the non-parametric approach.

\section{Conclusion}
This paper proposes orthogonal sharpness-aware vision language model (OSA-VLM) to address an emerging problem, source free cross domain continual learning (SFCDCL) featuring the knowledge transfer problem across two distinct domains having domain shifts under lifelong and privacy-constrained environments. OSA-VLM is developed under the differential LoRA idea with a random orthogonal down-projection matrix. The domain shift problem is overcome using the idea of dataset distillation while assuring the integrity and privacy of the source domain samples. The parameter learning process is governed by the SAM approach to prevent sharp loss surfaces and to drive toward flat local minima improving the generalization power. The classification decision is performed with the absence of any task IDs navigated by the non-parametric expert routing mechanism.

Our rigorous numerical evaluations using 21 SFCDCL problems demonstrate the advantage of OSA-VLM with up to $20\%$ margins over its predecessors. Our algorithm is only behind the prior art in the VisDA dataset but remains superior if compared with that of the single branch structure. The ablation study and the robustness analysis further substantiate our finding where each learning module offers positive contributions. In addition, we also configure our algorithm with the expert fusion mechanism using the orthogonality constraint to prevent the linear parameter growth. Yet, it still doesn't beat the parameter isolation mechanism as implemented in the OSA-VLM. A potential room for improvements also exists with a reliable expert routing policy enabling to close the gap with that of the oracle. The T-SNE analysis shows that a decent embedding quality is generated by our method. Our future study is devoted to address the problem of federated continual learning problem involving many clients under strict data privacy constraints.

\bibliographystyle{elsarticle-harv}
\bibliography{cas-refs}
\end{document}